\pdfoutput=1
\documentclass[journal]{IEEEtran}
\usepackage[T1]{fontenc}
\usepackage{amsmath,amssymb,amsthm}
\usepackage{graphicx}
\usepackage{booktabs,multirow,array}
\usepackage{algorithm}
\usepackage{algpseudocode}
\usepackage{cite}
\usepackage{url}
\usepackage{xcolor}
\usepackage{balance}
\newtheorem{proposition}{Proposition}
\newtheorem{theorem}{Theorem}

\newtheorem{definition}{Definition}
\newcommand{\figfile}[2]{\IfFileExists{figs/#1}{\includegraphics[#2]{figs/#1}}{\fbox{\parbox{0.9\linewidth}{\centering missing figure: \detokenize{#1}}}}}
\newcommand{\tabfile}[1]{\IfFileExists{tables_en/#1}{\input{tables_en/#1}}{\centering missing table: \detokenize{#1}}}

\begin{document}
\title{M-EAX: Matrix-Based Edge Assembly Crossover for Hierarchical Replenishment Routing}
\author{Jun~Zhang, Tong~Qian, Wei-Jie~Yu, and Eui~Jeong~Kwak\thanks{This work was supported in part by the National Research Foundation of Korea under Grants RS-2025-00555463 and RS-2025-25456394.}\thanks{J. Zhang is with Hanyang University ERICA Campus, Nankai University, and Chaoyang University of Technology (e-mail: junzhang@ieee.org). (Corresponding author.)}\thanks{T. Qian is with Nankai University (e-mail: qiantongnku@163.com).}\thanks{W.-J. Yu is with Sun Yat-sen University (e-mail: yuweijie6@mail.sysu.edu.cn).}\thanks{E. J. Kwak is with Hanyang University ERICA Campus (e-mail: dmlwjd0809@hanyang.ac.kr).}}
\markboth{Preprint}{Zhang \MakeLowercase{\textit{et al.}}: Matrix-Based EAX for Hierarchical Replenishment Routing}
\maketitle

\begin{abstract}
In national logistics, cities both demand and supply goods, and vehicles detour to served cities to reload. We study hierarchical multi-visit replenishment routing, where per-capita storage and allowed visits decrease geometrically with population level. The genetic algorithm with edge assembly crossover excels on the traveling salesman problem, but we prove its premises fail: the replenishment cost depends on the travel direction and is not a sum of arc costs, whereas the algorithm assumes undirected, additive edge costs. We propose a matrix-based edge assembly crossover (M-EAX) that represents the population by a successor matrix, finds alternating cycles by pointer doubling in logarithmically many matrix steps, and merges subtours, decodes and selects children in batches; we analyze its complexity and convergence. On 100 Korean cities, its mean route is 17.8\% shorter than that of a two-stage approach and 2.0\%--3.5\% shorter than those of three metaheuristics; an adapted hybrid genetic search matches its mean but varies twice as much. On Korean instances with up to 3557 nodes, where the departure centre refills the vehicle at every pass, it shortens two-stage routes by 8.4\%--53.2\% on average over five runs.
\end{abstract}

\begin{IEEEkeywords}
Edge assembly crossover, matrix-based evolutionary computation, replenishment routing, vehicle routing
\end{IEEEkeywords}

\section{Introduction}
Logistics route planning is usually modeled by the traveling salesman problem (TSP) and the vehicle routing problem (VRP) \cite{laporte1992,vidal2013}. The operation of a national logistics system, however, is far more complex than the TSP. In South Korea, for example, large cities such as Seoul and Busan have large populations and large storage facilities; they consume goods and also supply them. Small and medium cities have small demands and limited storage and handling capacity. A delivery vehicle has limited capacity: when the goods on board are not enough for the next city, it must detour back to a city that it has already visited and that can still supply goods and handle the vehicle. The choice of reload points changes the route length, and whether a reload is needed depends on the order and direction of the visits so far. Parts of this structure of ``levels, multiple visits and reloading on the way'' appear in inventory routing \cite{coelho2014,zhao2026irp}, intermediate facilities \cite{angelelli2002,avolio2025mdvrpitw}, refueling and recharging stations \cite{erdogan2012,kucukoglu2021evrp}, multiple trips \cite{cattaruzza2016}, multiple depots \cite{crevier2007}, two-echelon distribution \cite{sluijk2023review} and one-commodity pickup and delivery \cite{hernandez2022sd1pdtsp}; in a national logistics network, however, the reload points are the served cities themselves, and their reload capacity decreases with their level. This is the problem studied in this paper.

The genetic algorithm with edge assembly crossover (GA-EAX) \cite{nagata1997,nagata2013} is one of the most effective methods for the symmetric TSP; it finds optimal or near-optimal solutions on instances with hundreds of thousands of cities, and its restart version is the state of the art that recent improvements of the Lin--Kernighan--Helsgaun (LKH) heuristic set out to challenge \cite{heins2024lkh}. Its ideas have been extended to the asymmetric TSP \cite{nagata2012atsp}, to capacitated vehicle routing \cite{nagata2009cvrp,nagata2010vrptw} and, recently, to split delivery, min--max, location and cumulative routing problems \cite{he2023gEAX,he2023minmax,he2026clrp,zou2025tiea,zou2024llrp}. A natural idea is to compute the shortest route with GA-EAX first and insert reloads afterwards. Our experiments show that the resulting plans are about 22\% longer than those obtained by optimizing the replenishment cost directly. Symmetric GA-EAX represents tours by undirected edges and evaluates offspring from changes in edge length. Replenishment routing breaks both premises at once. Directed EAX variants for cumulative objectives send one child to local search \cite{zou2025tiea,zou2024llrp}. GA-EAX selects among several children per pair \cite{nagata2013}. Just as applying genetic algorithms to power electronic circuit design required redesigning representation and evaluation around the engineering problem \cite{zhang2006pec}, applying GA-EAX to replenishment logistics requires redesigning its representation, evaluation and computation.

The contributions of this paper are as follows.
\begin{enumerate}
\item \textbf{Failure mechanism.} On the hierarchical multi-visit replenishment model of \cite{anon2027}, we prove that the cost depends on the travel direction (Proposition~\ref{prop:dir}) and cannot be written as the sum of any arc costs (Proposition~\ref{prop:add}); hence the representation and evaluation of the original GA-EAX fail, and we quantify this failure experimentally.
\item \textbf{Matrix-based GA-EAX (M-EAX).} The whole population is represented by a successor matrix, the index form of the 0/1 route matrices used in matrix-based ant colony optimization \cite{sun2023maco}. We prove that the directed AB-cycles are exactly the nontrivial cycles of the permutation $\sigma_B^{-1}\circ\sigma_A$ and that the generated intermediate solution is always a permutation (Theorem~\ref{thm:ab}), and we find all AB-cycles in $O(\log n)$ matrix steps by pointer doubling (Theorem~\ref{thm:pd}). Subtour merging, replenishment decoding and entropy selection are executed in batches over all children, which makes the extra cost of fully decoding every child affordable.
\item \textbf{Complexity and convergence.} We analyze work and depth (Theorem~\ref{thm:cx}). Elitism and strict replacement imply finitely many population changes and termination under stagnation (Theorem~\ref{thm:conv}(i)--(ii)). With no stopping and an added ergodic perturbation, the best cost converges almost surely to the decoded optimum (Theorem~\ref{thm:conv}(iii)). The experiments omit this perturbation.
\item \textbf{Multiple vehicles, multiple centres and large-scale validation.} We extend the model to multiple vehicles and to vehicles starting from several regional centres. On the single-vehicle Korean 100-city instance we compare M-EAX with a two-stage method, ALNS \cite{ropke2006}, a matrix-based ant colony algorithm \cite{anon2027}, a memetic algorithm and hybrid genetic search \cite{vidal2022} adapted to our decoder, and we apply it with multiple vehicles and five regional centres; on Korean instances with 256, 1187 and 3557 nodes built from the September 2026 dong populations and on TSPLIB-derived instances with 1002 and 4461 nodes, we compare it with the two-stage method, the pure-TSP route and the adapted hybrid genetic search, with five runs per randomized method.
\end{enumerate}

Sections~II--IV review related work, define the model and examine GA-EAX. Sections~V--VIII present M-EAX, experiments, limitations and conclusions.

\section{Related Work}
\subsection{Edge Assembly Crossover}
Nagata and Kobayashi \cite{nagata1997} decompose the parent union $G_{AB}$ into cycles alternating A- and B-edges. EAX replaces A-edges with B-edges on selected cycles (the E-set), then merges subtours by 2-opt-type exchanges. GA-EAX \cite{nagata2013} uses single-cycle E-sets (EAX-Single) and an entropy-based selection and achieved state-of-the-art results on the TSP. It has since been hybridized with LKH \cite{zheng2023rhga}. Recent work also examines the AB-cycles themselves: a test using only portal vertices decides whether applying one AB-cycle yields a single tour \cite{heins2025repair}, and the partition crossover GPX3 finds its AB-cycles, the components of the union graph of two parents, in $O(n)$ time \cite{carvalho2025gpx3}.

EAX has been extended to many routing problems. Directed AB-cycles originate in the asymmetric TSP \cite{nagata2012atsp}; EAX for the capacitated VRP \cite{nagata2009cvrp} and the VRP with time windows \cite{nagata2010vrptw} sums edge costs and penalizes constraint violations. He, Hao and coauthors equalize vertex degrees in the two parents with dummy self-loops for split delivery \cite{he2023gEAX} and TSPs with profits \cite{he2023profits}, adding the splitting of multi-depot tours for capacitated location routing \cite{he2026clrp}; for the single- and multi-depot min--max multiple TSP they split such tours and merge subtours under the min--max objective \cite{he2023minmax}, and for the Hamiltonian $p$-median problem they merge or split cycles until exactly $p$ remain \cite{he2024hpmp}. A multi-route EAX is also used for clustered VRPs \cite{zhou2025cluvrp}. Side constraints written as edge costs let EAX solve a transformed TSP unchanged, as for the minsum multiple TSP with duplicated depots \cite{he2022mtsp} and the clustered TSP with a large inter-cluster edge cost \cite{lu2022ctsp}. Closest to our setting is the dedicated EAX (dEAX) of Zou et al., who observe that reversing a route changes the total waiting time of the customers; its AB-cycles alternate directed parental arcs, and merging several depots into one node turns them into AB-sequences \cite{zou2025tiea}. A three-parent version handles latency location routing \cite{zou2024llrp}. dEAX produces one child per crossover and merges its subtours by the length change of the exchanged arcs; the child is evaluated under the cumulative objective only in the subsequent local search \cite{zou2025tiea}.

None of these extensions computes EAX with matrix or batch operations. M-EAX shares the directed representation with \cite{nagata2012atsp,zou2025tiea,zou2024llrp}; unlike dEAX, it keeps GA-EAX's many children per pair of parents \cite{nagata2013}, decodes all of them on the true cost in batches, and characterizes and computes directed AB-cycles as permutation cycles.

\subsection{Replenishment, Intermediate Facilities and Multiple Trips}
Inventory routing decides delivery quantities and routes jointly \cite{coelho2014}; in a recent hybrid genetic search for it, retailers may be visited on several days and deliveries are limited by their maximum inventory, but vehicles do not reload during a route \cite{zhao2026irp}. Intermediate facilities let vehicles reload or unload en route \cite{angelelli2002}: with uncapacitated replenishment facilities and several depots, a reload between successive nodes is a replenishment arc whose cost accounts for the nearest facility \cite{avolio2025mdvrpitw}, and in multi-level waste collection vehicles unload at capacity-limited huts and transfer stations \cite{wei2024mlcarpif}. Two-echelon problems move goods through satellites \cite{sluijk2023review}, where city freighters may start further trips \cite{marques2022twoechelon} or freight is unloaded, stored and reloaded \cite{zhou2024twoechelon}. The green VRP requires refueling at stations \cite{erdogan2012}, and electric vehicles may recharge at stations between customers \cite{kucukoglu2021evrp}; bilevel ant colony algorithms build customer sequences, insert charging stations into the fixed routes, and update the pheromone with the costs of the repaired solutions \cite{jia2022cbaco,jia2022baco}. Multi-trip routing permits repeated depot returns \cite{cattaruzza2016} and multi-depot routing reloads between depots \cite{crevier2007}; with a heterogeneous fleet and time windows, vehicles may reload at different depots between trips, and branch and price solves many, though not all, instances with up to 40 customers optimally within two hours \cite{sahin2022mdmt}. We regard one-commodity pickup-and-delivery problems, in which every location supplies or demands goods, as structurally closest to ours: in the split-demand version, a customer may be visited several times up to a limit and used as a temporary buffer, and branch-and-cut solves instances with up to 60 customers \cite{hernandez2022sd1pdtsp}.

Large instances are usually solved by ALNS \cite{ropke2006} or hybrid genetic search \cite{vidal2012,vidal2022}; the open-source PyVRP implements the latter for the CVRP and the VRP with time windows and allows en-route reloads at depots with unlimited supply \cite{wouda2024pyvrp}. FILO \cite{accorsi2021filo} and FILO2 \cite{accorsi2024million} solve CVRPs with up to 30{,}000 and one million customers, respectively, and a FILO extension handles the rising and falling loads of simultaneous pickup and delivery \cite{cavaliere2024spd}. Almost all learning-based routing methods are studied with Euclidean distances \cite{zhou2025learning}. In cold-chain logistics the cost includes the quality loss of perishable goods, which depends on the delivery times; a buffer-based ant colony system schedules such deliveries dynamically, each vehicle being loaded once at the depot \cite{wu2022bacs}. In our problem, the reload points are the cities themselves, their supply and allowed visits are determined by their level and by earlier reloads, and whether a reload is needed depends on the visiting order and direction of the whole route. With facilities of infinite capacity, the cost of a reload between two nodes can be attached to an arc in advance \cite{avolio2025mdvrpitw}; here it cannot, and the route cost is not a sum of arc costs (Proposition~\ref{prop:add}).

\subsection{Matrix-Based and Tensorized Evolutionary Computation}
Matrix-based evolutionary computation, proposed by J. Zhang \cite{zhan2022}, stores the whole population and its state in matrices and rewrites per-individual loops as matrix operations, so as to exploit vector instructions, multiple cores and GPUs. For routing, matrix-based ant colony optimization (ACO) lets all ants construct their routes simultaneously \cite{sun2023maco,li2024maco}. Sun et al. store each individual of a balanced multiple TSP as a 0/1 city-to-city matrix with a single 1 in each row and column, i.e., a one-hot successor matrix, and run the matrix operations on a GPU \cite{sun2023maco}; matrix-based ACO and ant colony system for the TSP \cite{li2024maco,li2024macs} were followed by a matrix-based 2-opt that evaluates all 2-opt moves of one route at once \cite{qiu2027m2opt}, and a tensor-based ACO solves several set-meal design tasks in parallel \cite{sun2026taco}. Matrix-based differential evolution (DE) has been applied to tour multi-route planning \cite{sun2024mde}, heliostat fields \cite{duan2025heliostat} and UAV data collection \cite{bai2025uav}. On GPUs, frameworks and algorithms for tensorized evolutionary computation \cite{huang2025evox,liang2026tensor,liang2024rvea}, including ACO for the TSP \cite{yang2024tensoraco}, report large speedups over CPU implementations, and tree-based genetic programming pads trees of different sizes into fixed-shape arrays \cite{wu2026evogp}. The crossovers matrixized or tensorized in these works act on real-valued or index-valued vectors, such as the binomial crossover of DE \cite{sun2024mde,duan2025heliostat,bai2025uav} and simulated binary crossover \cite{liang2024rvea}, or run one GPU thread per individual \cite{wu2026evogp}; none of them matrixizes EAX or another edge-based crossover of permutations. We use the successor representation of \cite{sun2023maco} in index form and write AB-cycle decomposition, child construction, subtour merging, replenishment decoding and selection as matrix operations on the whole population or on all children.

\textbf{Relation to \cite{anon2027}.} Reference~\cite{anon2027} introduced the single-vehicle model, greedy decoder and Korean 100-city instance. Its load-aware matrix-based ant colony algorithm (MACO) batches route decoding and local move evaluation. It noted non-additivity of edge lengths and NP-hardness. We reuse these components without claiming novelty and include MACO as a baseline.

\section{Problem Model}
\subsection{Hierarchical Multi-Visit Replenishment Routing}
The single-vehicle model and decoder of Sections~III-A and III-B are those of \cite{anon2027}; the extension to multiple vehicles and centres in Section~III-C is new.

Let $V=\{0,1,\dots,n-1\}$ be the node set, with node 0 the departure centre, and let $D_{ij}$ be symmetric distances satisfying the triangle inequality. Nodes are ranked by population $p_i$ in decreasing order and divided into equal-sized levels; let $\ell_i$ be the level of node $i$. The demand, the amount that can be loaded per visit (storage) and the number of allowed visits are
\begin{align}
d_i=p_i/u,\quad s_i=\alpha\,q^{\ell_i-1}p_i/u,\nonumber\\
V_i=\max\{1,\mathrm{round}(V_1r^{\ell_i-1})\},\label{eq:param}
\end{align}
where $u$ is a population unit and $d_0=0$; storage equals population times a coefficient $\alpha q^{\ell-1}$ that decreases geometrically with the level, and the number of visits also decreases geometrically. The vehicle capacity is $Q$. The Korean 100-city instance uses $u=10^4$, $Q=400$, $\alpha=1$, $q=0.6$, $V_1=5$ and $r=0.8$ \cite{anon2027}; there $s_0>Q$. On the large instances of Section~VI-H the departure centre is treated as a distribution centre: $s_0$ is raised to at least $Q$, so that the vehicle leaves full and can fill up at every later pass through node~0.

A solution is a walk starting and ending at 0: every city is ``served'' exactly once (unloading $d_i$) and may be passed again after its service as a ``reload point''; the total number of passes through city $i$ does not exceed $V_i$ (the departure counts as one pass through node 0). Each time the vehicle passes city $h$ it can load $\min\{Q-L,\ s_h\}$, where $L$ is its current load; serving city $v$ requires $L\ge d_v$. The objective is to minimize the total distance plus a shortage penalty:
\begin{equation}
f=\mathrm{Dist}+M\cdot\mathrm{Short},\qquad M=1000. \label{eq:obj}
\end{equation}

\subsection{Visiting Order and Replenishment Decoding}
As in most metaheuristics for replenishment problems, we search over the service order $\pi$ (a permutation of $V\setminus\{0\}$) and let a decoder determine the replenishment plan: start from 0 with load $\min(Q,s_0)$; before moving to the next city $v$, if $L<d_v$, choose a reload point $h$ among the cities that have been served and still have remaining visits, with detour cost $\Delta_h=D_{uh}+D_{hv}-D_{uv}$ ($u$ is the current position); prefer the city whose reload suffices for $d_v$ with the smallest $\Delta_h$, otherwise take cities with the largest $\min\{Q-L,s_h\}/(\Delta_h+1)$ one after another (at most 64 detours before one service), and record any remaining deficit as a shortage, also when no city is available; on arriving at $v$, unload first and then reload; finally return to 0. Ties in both rules are broken by the smallest node index. Let $f(\pi)$ denote the decoded cost. Note that $\pi$ and its reverse $\pi^{R}$ correspond to the same undirected edge set, but their decoded costs generally differ (Proposition~\ref{prop:dir}).

\subsection{Multiple Vehicles and Multiple Depots}
Suppose there are $K$ vehicles. Following the way EAX handles the VRP \cite{nagata2009cvrp}, $K-1$ marker nodes are inserted into the permutation, cutting it into $K$ segments, one route per vehicle. With a single centre, all vehicles leave from 0; with multiple centres, given a set $H$ of centres (Seoul, Busan, Daegu, Daejeon and Gwangju for the Korean instance), each vehicle leaves fully loaded from the centre nearest to its first city and returns to the same centre after delivery. All vehicles leave at time 0 and travel at the same speed, so the distance a vehicle has driven since its departure is its clock. The visit counts of the cities are shared among all vehicles, and a vehicle may reload at a city served by another vehicle only if it arrives there no earlier than that service; vehicles do not wait. Every vehicle starts full; how departures and reload passes count against the visit limits of the centres is given in Supplementary Section~S5. The objective is either the total distance or the longest single-vehicle route plus $10^{-3}$ times the total distance; with equal speeds and no waiting, the longest route is proportional to the completion time.

\begin{proposition}\label{prop:np}
Hierarchical multi-visit replenishment routing is NP-hard.
\end{proposition}
\begin{proof}
Take $s_0\ge\sum_i d_i$ and $Q\ge\sum_i d_i$. The vehicle then carries all goods from the start, no visiting order needs any reload, and the problem reduces to the TSP (as also noted in \cite{anon2027}).
\end{proof}

\section{Why the Original GA-EAX Cannot Solve Replenishment Routing}
The efficiency of the original GA-EAX comes from two facts: (i) in the symmetric TSP a route and its reverse have the same cost, so a route can be represented by its undirected edge set and AB-cycles are decomposed in the undirected graph $G_{AB}$; (ii) the route cost is the sum of edge lengths, so the cost change of a child equals ``the total length of the B-edges added minus that of the A-edges removed'' plus the correction of subtour merging, which takes only $O(|\text{AB-cycle}|)$ time to compute, and selection is based on it. The following two propositions show that replenishment routing violates both premises.

\textbf{Example instance.} Five nodes lie on a line at $x=(0,-3,2,3,-2)$ with $D_{ij}=|x_i-x_j|$ and populations $p=(5,4,3,2,1)$, one node per level. With $u=\alpha=1$, $q=3/4$, $r=1/5$, $V_1=5$ and $Q=4$, \eqref{eq:param} gives $d=(0,4,3,2,1)$, $s=(5,3,27/16,27/32,81/256)$ and $V=(5,1,1,1,1)$; only node 0 can be used for a second pass. All routes below satisfy the visit limits and have no shortage.

\begin{proposition}[Direction dependence]\label{prop:dir}
There exist replenishment instances and permutations $\pi$ with $f(\pi)\neq f(\pi^{R})$. Hence no representation that depends only on the undirected edge set can distinguish good and bad solutions of the replenishment problem.
\end{proposition}
\begin{proof}
On the example instance, the order $(4,1,3,2)$ decodes to the walk $0\to4\to0\to1\to3\to0\to2\to0$ of length 20, and its reverse $(2,3,1,4)$ to $0\to2\to3\to0\to1\to4\to0$ of length 12. Both orders correspond to the same undirected tour but have different costs.
\end{proof}

On 100 Korean cities, reversing 30 final M-EAX orders raises mean distance from 2995.3 to 4788.5~km (ratios 1.42--1.88, mean 1.60). For distance-only 2-opt local optima, the mean and maximum directional differences are 14.9\% and 63.8\%.

\begin{proposition}[Non-additivity]\label{prop:add}
There exist replenishment instances for which no arc cost function $c:V\times V\to\mathbb{R}$ (with $c_{ij}\neq c_{ji}$ allowed) satisfies $f(\pi)=\sum_{(i,j)\in A(\pi)}c_{ij}$ for all permutations, where $A(\pi)$ is the arc set of the closed tour $0\to\pi\to0$.
\end{proposition}
\begin{proof}
If $f$ were a sum of arc costs, then for any two groups of permutations $\{\pi_1,\pi_2,\pi_3\}$ and $\{\pi'_1,\pi'_2,\pi'_3\}$ with the same multiset of arcs, we would have $\sum_k f(\pi_k)=\sum_k f(\pi'_k)$. On the example instance, the groups $\{(1,2,3,4),(2,4,3,1),(4,1,3,2)\}$ and $\{(1,3,2,4),(2,3,4,1),(4,3,1,2)\}$ have the same arc multiset (both are $\{01,02,04,10,12,13,20,23,24,31,32,34,40,41,43\}$), but their decoded costs are $20+20+20=60$ and $20+16+20=56$, a contradiction.
\end{proof}

Proposition~\ref{prop:add} shows that even with directed arcs (as in the EAX for the asymmetric TSP \cite{nagata2012atsp}), a child cannot be evaluated by looking only at the replaced edges, as the original does: the cost change caused by the same AB-cycle in different parents depends on the load state of the whole route outside the cycle. Cumulative objectives raise a related difficulty, since the contribution of an arc depends on its position in the route; in dEAX, however, each crossover yields a single child, which is evaluated only after mutation and local search \cite{zou2025tiea}. Three consequences follow.
\begin{enumerate}
\item \textbf{Representation}: a directed representation is required, as for cumulative objectives \cite{zou2025tiea,zou2024llrp}, and both directions should be kept in the initial population; otherwise arcs of the other direction enter the population only through subtour merging, which may add arcs that neither parent has.
\item \textbf{Evaluation}: a child cannot be evaluated from the replaced arcs alone; it must be decoded at least from the first position where it differs from its parent (our implementation decodes every child from the start), so the cost of evaluating one child grows from $O(|\text{AB-cycle}|)$ to $O(n(1+R))$, where $R$ is the number of reload searches of the route.
\item \textbf{Limits of the two-stage method}: computing the shortest TSP route first and inserting reloads afterwards ties the plan to the direction and order of the TSP route, and cannot reach plans whose order is adjusted for replenishment.
\end{enumerate}
Section~VI-B quantifies these three points experimentally. Consequence~2 is the most expensive: GA-EAX produces thousands of children per generation, and each of them must be decoded in full. This is the problem that M-EAX solves with batched matrix computation.

\section{Matrix-Based GA-EAX (M-EAX)}
\subsection{Successor-Matrix Representation}
A route (single vehicle) is a cyclic permutation $\sigma$ of $V$: $\sigma(i)$ is the successor of $i$. The population is represented by the successor matrix $\mathbf{S}\in\{0,\dots,n-1\}^{N\times n}$, whose $k$-th row is $\sigma_k$; the inverse $\sigma_k^{-1}$ (predecessors) is obtained by one scatter operation, $\mathbf{S}^{-1}[k,\mathbf{S}[k,i]]=i$. Viewing $\sigma$ as a permutation matrix $P_\sigma$, the 0/1 form in which the matrix-based ACO of \cite{sun2023maco} stores routes, the composition $\sigma_B^{-1}\circ\sigma_A$ below corresponds to $P_B^{\top}P_A$, but in practice it needs only one row-wise index (gather) operation, costing $O(n)$ instead of $O(n^2)$.

\subsection{Matrix Characterization of Directed AB-Cycles}
\begin{definition}
A directed AB-cycle of parents $\sigma_A,\sigma_B$ is an alternating sequence $u_1\to\sigma_A(u_1)\leftarrow u_2\to\sigma_A(u_2)\leftarrow\cdots\leftarrow u_1$, whose forward arcs come from A and whose backward arcs $(u_{t+1},\sigma_B(u_{t+1}))$ come from B, with $\sigma_B(u_{t+1})=\sigma_A(u_t)$; it has at least two A-arcs, ends at its first return to $u_1$, and its cyclic shifts are the same AB-cycle.
\end{definition}

\begin{theorem}\label{thm:ab}
Let $\pi=\sigma_B^{-1}\circ\sigma_A$. Then: (i) $u$ is a fixed point of $\pi$ if and only if $\sigma_A(u)=\sigma_B(u)$, i.e., the arc $(u,\sigma_A(u))$ is common to A and B; (ii) every nontrivial cycle $C$ of $\pi$ corresponds to exactly one directed AB-cycle with $|C|$ A-arcs and $|C|$ B-arcs, and vice versa; (iii) for any union $E$ of cycles of $\pi$ (an E-set), the intermediate solution
\begin{equation}
\sigma_C(u)=\begin{cases}\sigma_B(u),&u\in E,\\ \sigma_A(u),&u\notin E\end{cases}
\label{eq:child}
\end{equation}
is a permutation of $V$, i.e., it consists of vertex-disjoint directed subtours.
\end{theorem}
\begin{proof}
(i) $\pi(u)=u\iff\sigma_A(u)=\sigma_B(u)$. (ii) For $u\in C$, the A-arc $(u,\sigma_A(u))$ and the B-arc $(\pi(u),\sigma_B(\pi(u)))$ share their head, because $\sigma_B(\pi(u))=\sigma_B(\sigma_B^{-1}(\sigma_A(u)))=\sigma_A(u)$. Alternating A-arcs (forward) and B-arcs (backward) along $u,\pi(u),\pi^2(u),\dots$ returns to $u$ after $|C|$ steps, giving a directed AB-cycle; different cycles use disjoint arcs, and every non-common arc belongs to exactly one cycle. Conversely, the tails of two consecutive A-arcs of a directed AB-cycle satisfy $u_{t+1}=\sigma_B^{-1}(\sigma_A(u_t))=\pi(u_t)$, so its set of tails is a cycle of $\pi$. (iii) Since $\pi(E)=E$, we have $\sigma_B^{-1}(\sigma_A(E))=E$, i.e., $\sigma_A(E)=\sigma_B(E)$. Thus $\sigma_C$ maps $E$ onto $\sigma_B(E)=\sigma_A(E)$ and $V\setminus E$ onto $\sigma_A(V\setminus E)=V\setminus\sigma_A(E)$; the two images are disjoint and their union is $V$, so $\sigma_C$ is a bijection.
\end{proof}

Theorem~\ref{thm:ab} turns AB-cycle decomposition into the cycle decomposition of a permutation: for the whole population, with $A,B$ the row indices of the paired parents, $\boldsymbol{\Pi}=\mathbf{S}_B^{-1}[\,\cdot\,,\mathbf{S}_A]$ needs one row-wise index operation, and \eqref{eq:child} for all children is a single $\mathrm{where}(\mathbf{M},\mathbf{S}_B,\mathbf{S}_A)$, with $\mathbf{M}$ the vertex mask matrix of the selected AB-cycles.

\begin{theorem}\label{thm:pd}
For a matrix $\boldsymbol{\Pi}\in\{0,\dots,n-1\}^{N\times n}$ of $N$ permutations, let $\boldsymbol{\Lambda}^{(0)}[k,u]=u$, $\mathbf{P}^{(0)}=\boldsymbol{\Pi}$, and iterate
\begin{align}
\boldsymbol{\Lambda}^{(t+1)}&=\min\big(\boldsymbol{\Lambda}^{(t)},\ \boldsymbol{\Lambda}^{(t)}[\,\cdot\,,\mathbf{P}^{(t)}]\big),\nonumber\\
\mathbf{P}^{(t+1)}&=\mathbf{P}^{(t)}[\,\cdot\,,\mathbf{P}^{(t)}].
\end{align}
After $\lceil\log_2 n\rceil$ rounds, $\boldsymbol{\Lambda}[k,u]$ equals the smallest vertex index in the cycle of $\pi_k$ containing $u$. The total work is $O(Nn\log n)$ and the parallel depth is $O(\log n)$.
\end{theorem}
\begin{proof}
By induction, $\mathbf{P}^{(t)}[k,\cdot]=\pi_k^{2^t}$ and $\boldsymbol{\Lambda}^{(t)}[k,u]=\min\{u,\pi_k(u),\dots,\pi_k^{2^t-1}(u)\}$. Cycle lengths do not exceed $n$, so once $2^t\ge n$ the minimum covers the whole cycle. Each round consists of two row-wise index operations and one element-wise minimum, all $O(Nn)$ and fully parallel \cite{jaja1992}.
\end{proof}

Once the labels $\boldsymbol{\Lambda}$ are known, the size and representative vertex of each AB-cycle and the random choice of E-sets reduce to counting and sorting on $\boldsymbol{\Lambda}$. M-EAX uses EAX-Single: for each pair of parents, at most $N_{\mathrm{ch}}$ AB-cycles are chosen at random, each producing one child. GPX3 takes $O(n)$ sequential time per pair \cite{carvalho2025gpx3}. Pointer doubling uses $O(n\log n)$ work per pair and $O(\log n)$ depth across pairs.

\subsection{Batch Subtour Merging}
An intermediate solution $\sigma_C$ generally contains several subtours, whose labels are also obtained by Theorem~\ref{thm:pd}, for all children at once (whereas \cite{heins2025repair} tests one AB-cycle at a time). For all children with more than one subtour, the following is done simultaneously: take the smallest subtour $U$ of each row and, among the $k$ nearest neighbors $w\notin U$ of vertices $u\in U$, find the directed 2-exchange (swapping the successors of $u$ and $w$) that minimizes
\begin{equation}
\delta(u,w)=D_{u,\sigma(w)}+D_{w,\sigma(u)}-D_{u,\sigma(u)}-D_{w,\sigma(w)},
\end{equation}
which merges $U$ into the subtour of $w$; only the vertices of $U$ are examined, so the matrices are sparse. This is repeated until every child has a single tour. Distance serves here as a surrogate criterion for merging; the replenishment cost is determined by the subsequent decoding.

\subsection{Synchronous Batch Decoding of All Children}
Let $C$ be the number of children in a generation. The decoder maintains $C$-dimensional vectors of positions, loads, distances and shortages and $C\times n$ matrices of visit counts and served flags, and advances along the successor pointers of all children synchronously for $n-1$ steps. In each step, the children with insufficient load compute their detour-cost matrix $D[\mathbf{c},:]+D[:,\mathbf{v}]^{\top}-D[\mathbf{c},\mathbf{v}]$ at once and select reload points by the rules of Section~III-B. Because the replenishment recursion must proceed sequentially along a route, decoding takes $n-1$ synchronous steps, but each step processes all $C$ children, independently of their number. We apply the colony decoder of \cite{anon2027} to all children.

\subsection{Entropy Selection on the True Cost}
We keep the edge-entropy selection of GA-EAX \cite{nagata2013}, but the cost change $\Delta L=f(A)-f(y)$ uses the true decoded cost. The edge-frequency matrix $\mathbf{F}\in\mathbb{N}^{n\times n}$ is obtained by one scatter-add, and the entropy change $\Delta H$ of a child $y$ relative to parent A involves only the positions where $\sigma_y\neq\sigma_A$, so it is computed for all children at once with mask matrices. The evaluation is $\Delta L/\varepsilon$ ($\Delta H\ge0$) or $\Delta L/(-\Delta H)$ ($\Delta H<0$); each parent is replaced by the child with the largest evaluation and $\Delta L>0$. All parents are replaced synchronously, which is the only difference between the matrix implementation and the original pair-by-pair sequential replacement.

\subsection{Algorithm}
Algorithm~\ref{alg:meax} gives the main loop of M-EAX. The initial population consists of $N$ ``randomized nearest neighbor plus 2-opt'' routes, half of which are reversed (consequence~1). The algorithm stops after $G$ generations without improvement, and finally applies a decoder-aware batch local search (2-opt and relocation, with candidate moves decoded in batches, as in \cite{anon2027}) to the best solution. Multiple vehicles and multiple depots only require replacing the decoder and the distance matrix used for subtour merging; all other steps are unchanged.

\begin{algorithm}[t]
\caption{Matrix-based GA-EAX (M-EAX)}
\label{alg:meax}
\small
\begin{algorithmic}[1]
\Require instance, population size $N$, children per pair $N_{\mathrm{ch}}$, neighbors $k$, stagnation limit $G$
\Ensure best visiting order and its replenishment plan
\State generate $N$ initial routes (half reversed) as the successor matrix $\mathbf{S}$; batch-decode to obtain $\mathbf{f}$
\Repeat
  \State random permutation $\rho$; pairs $A=\rho$, $B=\mathrm{roll}(\rho,-1)$
  \State $\boldsymbol{\Pi}\leftarrow\mathbf{S}_B^{-1}[\,\cdot\,,\mathbf{S}_A]$; cycle labels $\boldsymbol{\Lambda}$ by pointer doubling (Theorem~\ref{thm:pd})
  \State choose at most $N_{\mathrm{ch}}$ AB-cycles per pair; $\mathbf{S}_C\leftarrow\mathrm{where}(\mathbf{M},\mathbf{S}_B,\mathbf{S}_A)$
  \State batch subtour merging ($k$-nearest-neighbor directed 2-exchange)
  \State synchronous batch decoding of all children, giving $\mathbf{f}_C$
  \State edge-entropy selection with synchronous replacement of parents
\Until{the budget is used up or no improvement for $G$ generations}
\State batch local search on the best solution
\end{algorithmic}
\end{algorithm}

\begin{figure}[t]
\centering
\figfile{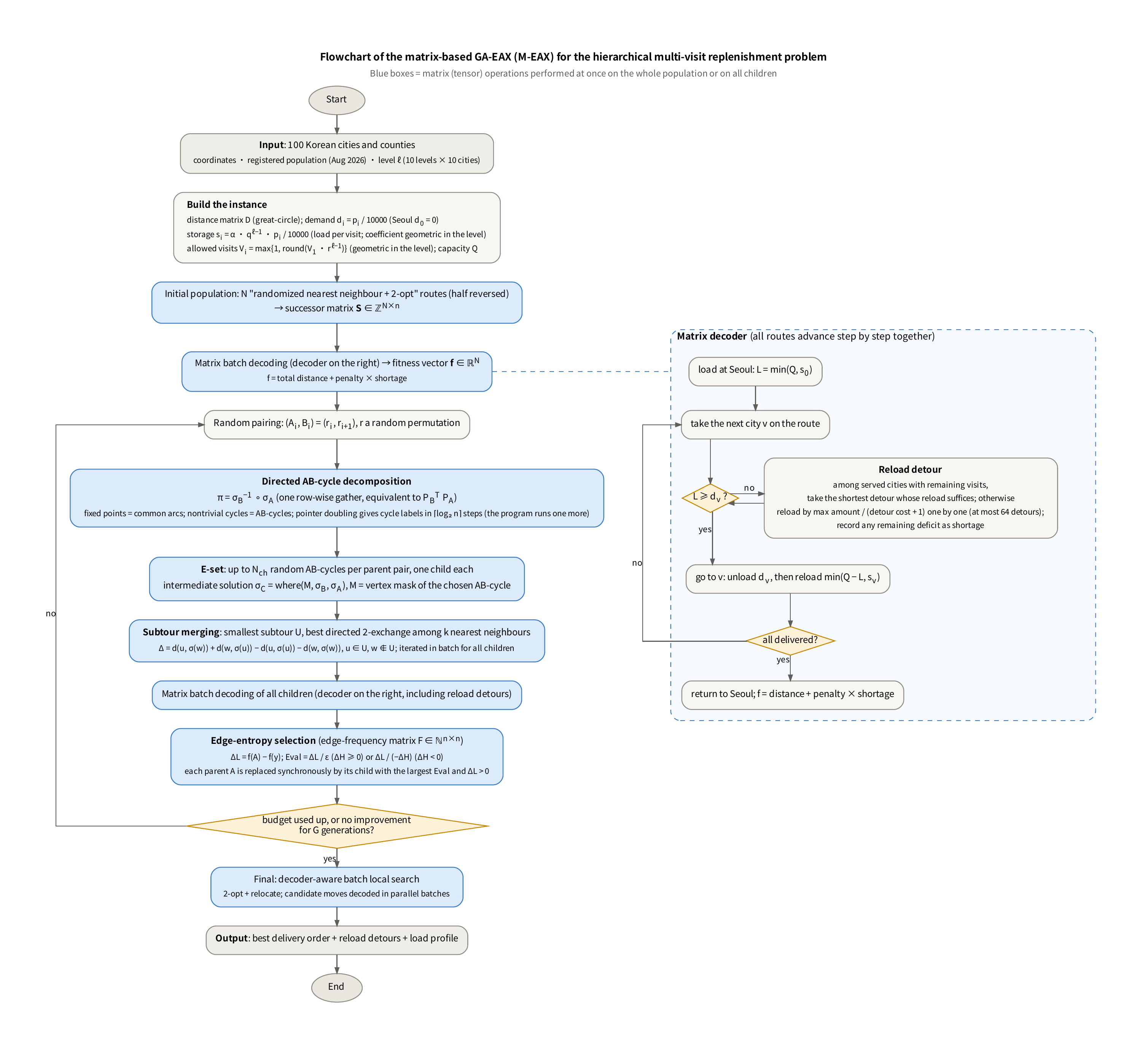}{width=\linewidth}
\caption{Flowchart of M-EAX. Blue boxes are matrix operations performed at once on the whole population or on all children; the right part is the synchronous batch decoder.}
\label{fig:flow}
\end{figure}

\subsection{Complexity}
\begin{theorem}\label{thm:cx}
Let $C\le N N_{\mathrm{ch}}$ be the number of children per generation, $m_s$ the average number of merges per child, $\bar u$ the average size of the smallest subtour, $\phi$ the fraction of merges in which no $k$-nearest neighbor lies outside the smallest subtour (so that all outside vertices are scanned), $\bar u_F$ the average size of the smallest subtour in these merges, and $R$ the average number of reloads per route. One generation of M-EAX costs
\begin{multline}
O\big(Nn\log n + Cn\log n + Cn\,(m_s+R+1)\\
 + C m_s(\bar u k+\phi\bar u_F n) + n^2\big)
\end{multline}
work, with $O(n^2+Cn)$ memory for the distance, edge-frequency and child matrices. In an idealized parallel model with one group of processors per child and $N,N_{\mathrm{ch}}\le n^{O(1)}$, the parallel depth is $O\big((\hat m_s+n+\hat R)\log n\big)$, where $\hat m_s$ is the largest number of merges of a child and $\hat R$ is the sum, over the decoding steps, of the largest number of reloads of a child at that step (Supplementary Section~S6).
\end{theorem}
A loop implementation over the children performs the same work but has parallel depth $\Omega(Cn)$. Therefore, under the idealized model and when the children have balanced work, the speedup of M-EAX on vector processors or GPUs can reach $\Theta(C)$; Section~VI-E reports single-core measurements (GPUs were not tested). The proofs of Theorems~\ref{thm:cx} and~\ref{thm:conv} are given in Supplementary Section~S6.

\subsection{Convergence}
\begin{theorem}\label{thm:conv}
(i) In M-EAX the cost of each individual is non-increasing, and so is the best cost in the population; (ii) even without an evaluation limit, the population can change only finitely many times, so under the rule ``stop when the best cost has not improved for $G$ consecutive generations'' the algorithm stops after finitely many generations; (iii) if the stopping rule is removed and, in each generation, the worst individual is replaced, independently of the past, by a uniformly random permutation with probability $\epsilon>0$ (all other rules unchanged), the best-so-far cost converges to $\min_\pi f(\pi)$ with probability 1.
\end{theorem}
\textbf{Relation to the program used in the experiments.} Part (iii) follows the standard argument for elitist algorithms with an ergodic perturbation \cite{rudolph1994}. Experiments omit the perturbation. Standard runs stop at stagnation, budget exhaustion or absence of AB-cycles. Large runs stop only by time. Only (i) and (ii) apply. Part (iii) is a limit property of the framework, without a convergence rate, and refers to the decoded objective $f(\pi)$, whose gap to the true replenishment optimum is discussed in Section~VII.

\section{Experiments}
\subsection{Experimental Setup}
\begin{figure}[t]
\centering
\figfile{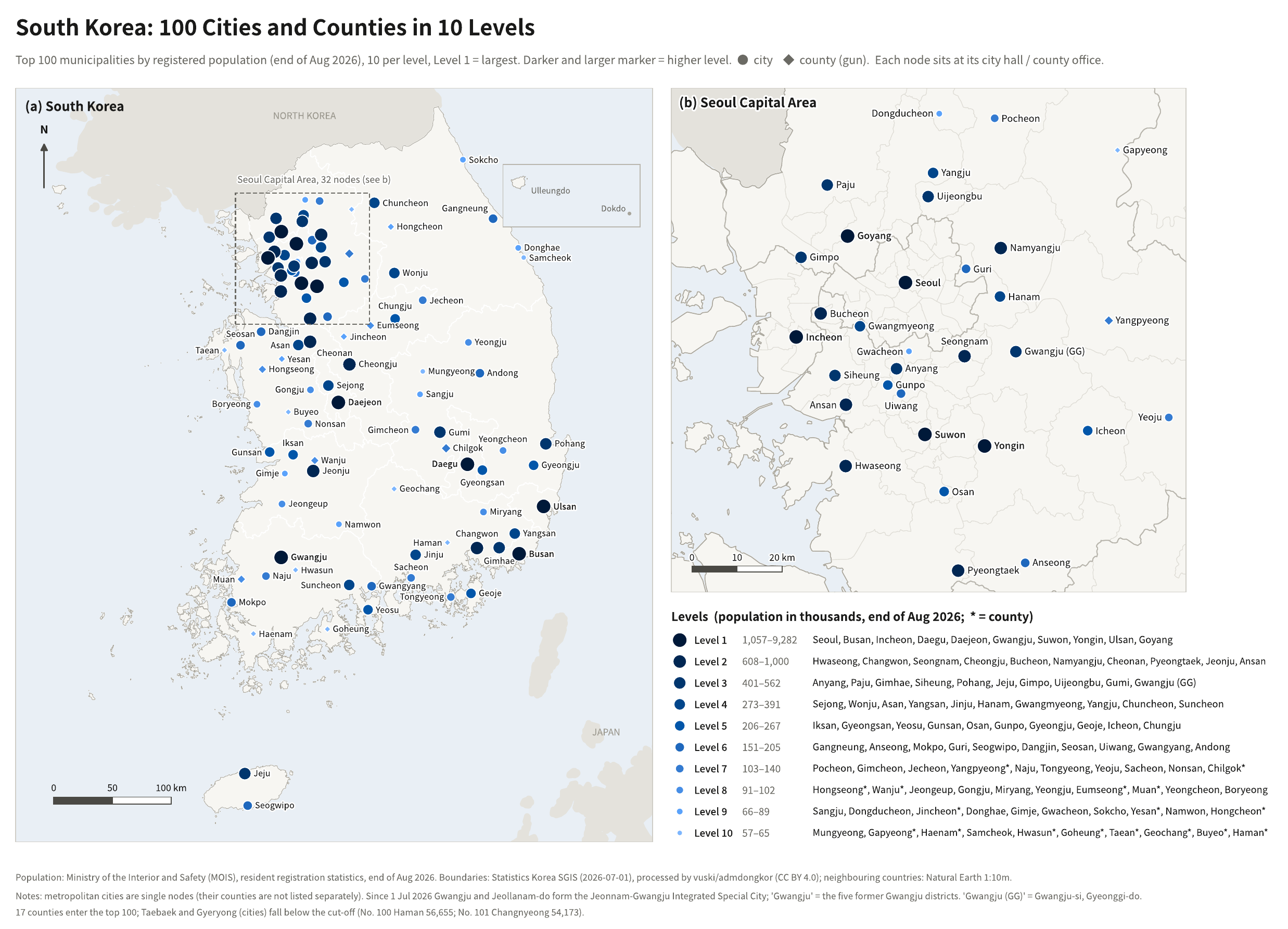}{width=\linewidth}
\caption{The 100 Korean cities and counties divided into 10 levels by population (darker and larger markers indicate higher levels); the right panel enlarges the capital area.}
\label{fig:map}
\end{figure}

\textbf{Instance.} The Korean 100-city instance is the same as in \cite{anon2027}: the 100 most populous cities and counties by registered population at the end of August 2026 \cite{mois2026}, with administrative boundaries of 1 July 2026 \cite{admdongkor}; node 0 is Seoul, the nodes are divided into 10 levels by population (Fig.~\ref{fig:map}), and by default $Q=400$, $\alpha=1$, $q=0.6$, $V_1=5$ and $r=0.8$, with great-circle distances. The total demand is 3961.2; if every city is visited once, reloading on the way covers at most 69.6\% of the demand, so reload detours are unavoidable. The shortest pure-TSP route is 2646.0~km long (found by LKH \cite{helsgaun2000} with the LKH-3 implementation \cite{helsgaun2017}; its optimality on the metre-rounded distance matrix was verified by integer programming in \cite{anon2027}), a lower bound on the total distance. Large instances are described in Section~VI-H.

\textbf{Competitors.} (1) Two-stage GA-EAX runs our successor-based EAX with synchronous replacement on the pure-TSP objective of the original GA-EAX, then decodes all 300 final routes in both directions with replenishment (600 decodings) and keeps the best, without a final local search. It used 53{,}375 evaluations on average (M-EAX, which stops by stagnation, 251{,}738; ALNS, MACO, GA-LS and HGS-R the full budget) and measures what is lost by selecting on route length and decoding afterwards; it is not the published GA-EAX software. (2) ALNS \cite{ropke2006}: random, worst, Shaw and segment removal; greedy insertion in random order and regret insertion, with candidate insertion positions decoded in batches; simulated-annealing acceptance and adaptive weights. These operators form the standard starting set recommended by a ranking of ALNS operators for VRPs \cite{voigt2025alns}, except that our Shaw removal uses distance only. (3) MACO \cite{anon2027}: a load-aware matrix-based ant colony algorithm that chooses the next city by the pseudorandom proportional rule of ant colony system \cite{dorigo1997}; we use its MACO+$\Phi$ variant ($\lambda=2$, $\theta=1$; seeds 0--29, against 200--229 in \cite{anon2027}). (4) GA-LS: a memetic algorithm combining OX crossover, inversion mutation and batch local search \cite{moscato2003}. (5) The loop version processes pairs and children sequentially and replaces parents pair by pair. (6) HGS-R: hybrid genetic search \cite{vidal2012,vidal2022} with our decoder. As in HGS-CVRP, binary tournaments use cost and diversity ranks. Diversity averages directed broken-pairs distances to close neighbors. OX produces children for local search. Above $\mu+\lambda$, selection removes clones first, then individuals with the worst biased fitness. Split is replaced by our decoder, education uses the batch local search of the other algorithms until no improvement, and the initial routes are generated as in M-EAX. Of four settings tried on five separate seeds, $\mu=12$ and $\lambda=20$ were best and are used (Supplementary Section~S3).

\textbf{Settings.} All algorithms use the same decoder and count decodings as function evaluations (FEs), with a budget of $3\times10^5$. The loop implementation is run 10 times and all others 30 times independently. Except for the two-stage method, every algorithm applies the same batch local search to its best solution at the end. M-EAX uses $N=300$, $N_{\mathrm{ch}}=30$, $k=10$ and $G=50$, the usual settings of GA-EAX \cite{nagata2013}. Statistical tests use the two-sided Wilcoxon rank-sum test at the 0.05 level \cite{derrac2011}, exact for the five runs per method on the large instances. The platform is a 2-core Intel Xeon CPU with AVX-512, one process per run.

\textbf{Implementation and reproducibility.} The experiments on the 100-city instance were run on the platform above, and those on the large instances on two identical Windows servers (Section~VI-H). An independent reimplementation with the same random number generators, summation order and sorting tie order reproduces all 100-city runs bit for bit on Linux and a separate Windows computer; with the time rule of Section~III-C it also produced the runs of Table~\ref{tab:multi} (Supplementary Section~S1). Its decoder re-evaluates the best routes of all large-instance runs, matching 71 of the 75 reported costs bit for bit and the other 4 within $10^{-12}$ (last-bit differences in distance arrays).

\subsection{Experimental Evidence of the Failure of the Original GA-EAX}
\begin{figure*}[t]
\centering
\figfile{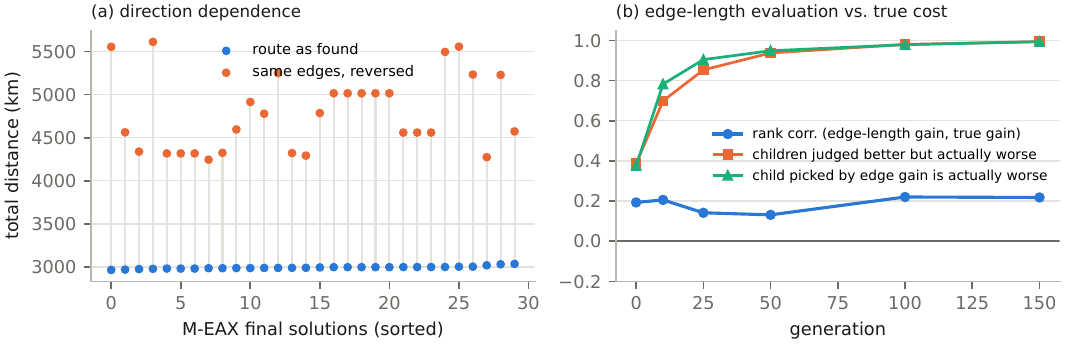}{width=0.80\textwidth}
\caption{Failure mechanism of the original GA-EAX on the replenishment problem. (a) Distance of the 30 final M-EAX solutions in both directions; (b) rank correlation between edge-length and true replenishment-cost changes, and misjudgment rates of the original EAX, versus generation (average of 5 seeds).}
\label{fig:fail}
\end{figure*}

Fig.~\ref{fig:fail} quantifies the failure of the original GA-EAX at three levels.

\textbf{Representation.} As noted in Section~IV, traveling the same edges in the opposite direction changes the cost by 60\% on average (Fig.~\ref{fig:fail}(a)). The original GA-EAX, which represents routes by undirected edge sets, cannot distinguish the two plans.

\textbf{Evaluation.} We compared edge-length and decoded gains on M-EAX offspring from five seeds (about 1000--2500 children per generation, Fig.~\ref{fig:fail}(b)). Their rank correlation is only 0.13--0.22, i.e., almost unrelated. From initialization to generation 150, the fraction of apparent improvements that worsened decoded cost rose from 39\% to 99\%. For children selected by the original rule it rose from 38\% to 99\%, with mean losses of 324--457~km per selection. The closer the population is to good replenishment plans, the more the original evaluation pulls the search back toward ``shorter pure-TSP routes with worse replenishment''.

\textbf{Result.} In 24 of the 30 runs of the two-stage GA-EAX, the first stage converged to the optimal pure-TSP route (2646.0~km), which decodes to 3661.4~km with replenishment; the 30 runs average 3643.7~km with a best of 3514.8~km, 21.6\% longer than the M-EAX mean of 2995.3~km (Table~\ref{tab:main}). The shortest pure-TSP route does not give the best replenishment plan: its visiting order is fixed before the reloads are inserted, so the order cannot be adjusted for replenishment.

\subsection{Results on the Korean 100-City Single-Vehicle Instance}
\begin{figure*}[t]
\centering
\figfile{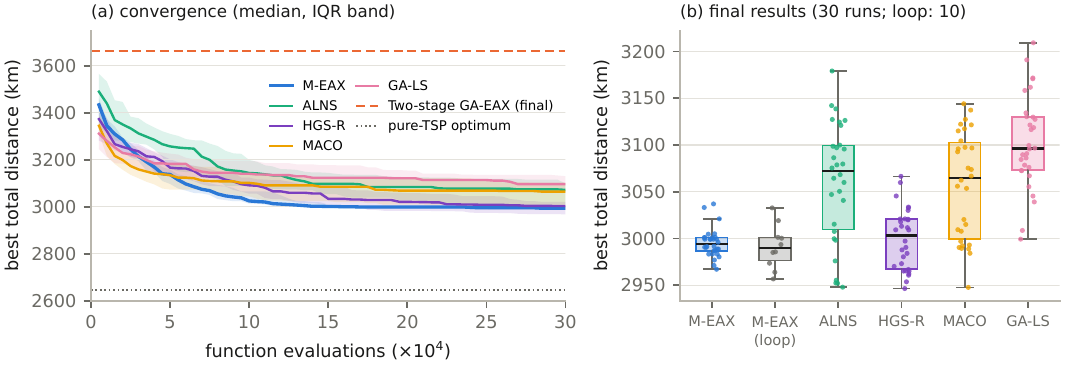}{width=0.80\textwidth}
\caption{Korean 100-city single-vehicle instance. (a) Median convergence over 30 runs (band: interquartile range; lines: final two-stage median and optimal pure-TSP length). (b) Final results (10 runs for loop M-EAX, 30 otherwise; MACO is MACO+$\Phi$ of \cite{anon2027}).}
\label{fig:conv}
\end{figure*}

\begin{figure*}[t]
\centering
\figfile{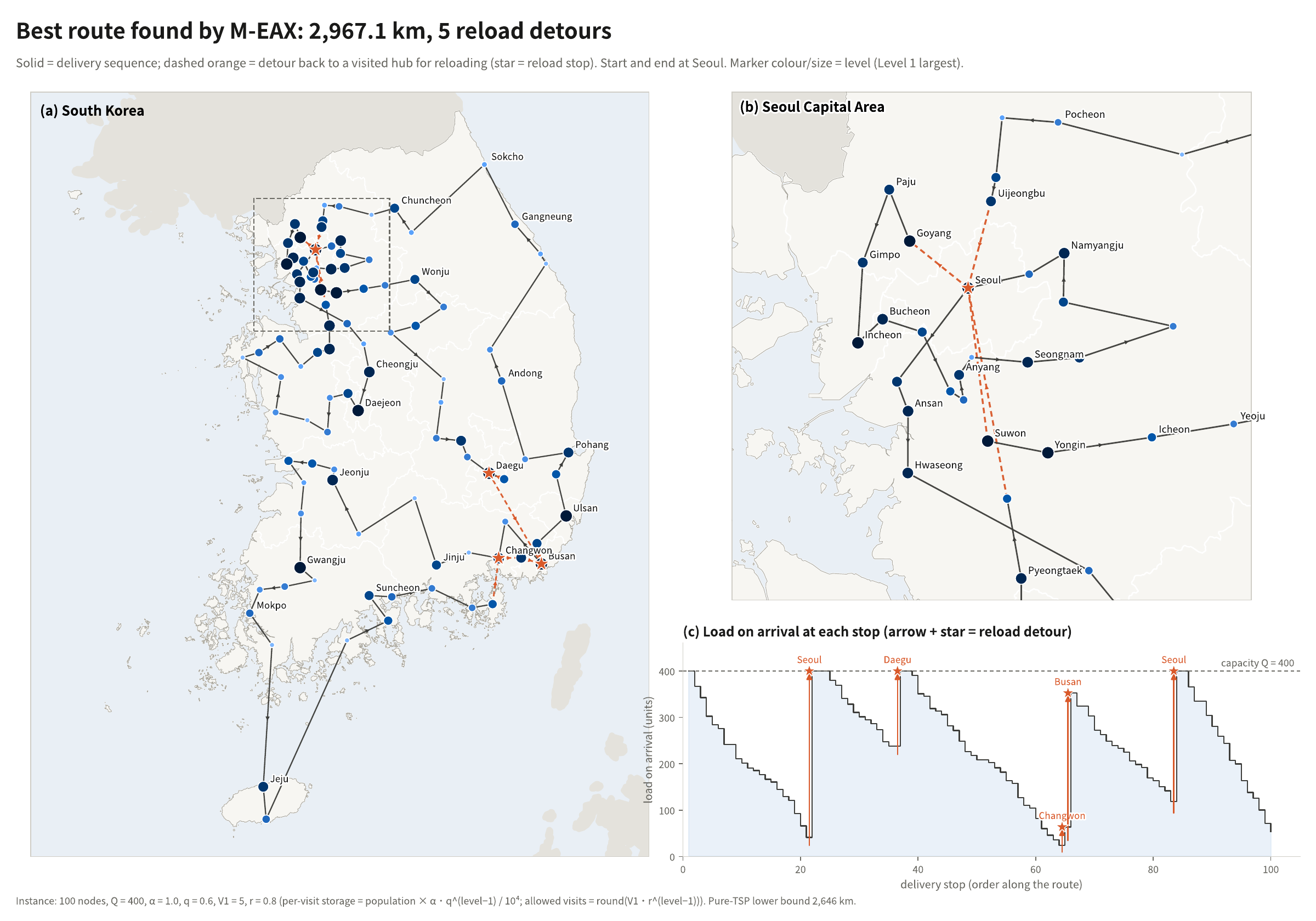}{width=0.66\textwidth}
\caption{Best plan found by M-EAX (2967.1~km, five reload detours). Solid lines: delivery order; dashed lines: detours back for reloading; stars: reload points; (c) load on arrival at each city.}
\label{fig:route}
\end{figure*}

\begin{table}[t]
\centering
\caption{Results on the Korean 100-city single-vehicle replenishment problem ($3\times10^5$ evaluations; km)}
\label{tab:main}
\setlength{\tabcolsep}{3pt}
\resizebox{\columnwidth}{!}{\begin{tabular}{@{}lrrrrrrrc@{}}
\toprule
Algorithm & Runs & Mean & Std & Best & Worst & Reloads & Time/s & $p$-value \\
\midrule
\textbf{M-EAX} & 30 & \textbf{2{,}995.3} & \textbf{15.4} & \textbf{2{,}967.1} & \textbf{3{,}037.0} & 4.7 & 24 & -- \\
M-EAX (loop impl.) & 10 & 2{,}991.2 & 23.6 & 2{,}956.8 & 3{,}032.7 & 4.7 & 124 & 0.563 $\approx$ \\
Two-stage GA-EAX & 30 & 3{,}643.7 & 43.2 & 3{,}514.8 & 3{,}661.4 & 7.2 & 15 & 2.9e-11 $+$ \\
ALNS & 30 & 3{,}060.2 & 63.8 & 2{,}947.9 & 3{,}179.1 & 5.5 & 90 & 5.4e-5 $+$ \\
HGS-R & 30 & 2{,}999.3 & 32.6 & 2{,}946.5 & 3{,}066.4 & 5.1 & 66 & 0.779 $\approx$ \\
MACO+$\Phi$ \cite{anon2027} & 30 & 3{,}056.5 & 56.9 & 2{,}947.7 & 3{,}144.1 & 5.4 & 67 & 2.7e-5 $+$ \\
GA-LS & 30 & 3{,}103.3 & 50.3 & 2{,}999.3 & 3{,}209.3 & 5.0 & 89 & 9.4e-11 $+$ \\
\bottomrule
\end{tabular}}\\[2pt]
\footnotesize Note: $p$-values are from the Wilcoxon rank-sum test against M-EAX ($+$: M-EAX significantly better; $-$: significantly worse; $\approx$: no significant difference). Two-stage GA-EAX optimizes the pure-TSP length, then decodes every final route in both directions with replenishment and keeps the best. The times of HGS-R and MACO were measured in later sessions and are not directly comparable with the others. The optimal pure-TSP route length is 2646.0 km.
\end{table}
Table~\ref{tab:main} and Fig.~\ref{fig:conv} show the results on the Korean 100-city single-vehicle instance. M-EAX averages 2995.3~km with a standard deviation of 15.4~km and a best of 2967.1~km, taking 23.6~s per run on average. Compared with the baselines:
\begin{itemize}
\item two-stage GA-EAX averages 3643.7~km, 21.6\% longer;
\item ALNS averages 3060.2~km, 2.2\% longer ($p=5.4\times10^{-5}$);
\item MACO+$\Phi$ \cite{anon2027} and GA-LS average 3056.5~km and 3103.3~km, 2.0\% and 3.6\% longer ($p=2.7\times10^{-5}$, $9.4\times10^{-11}$). The best single runs of MACO (2947.7~km) and ALNS (2947.9~km) are both about 0.65\% shorter than the best M-EAX run, but their standard deviations are about four times that of M-EAX;
\item HGS-R averages 2999.3~km, 0.1\% longer than M-EAX ($p=0.78$, not significant); its best run (2946.5~km) is 0.7\% shorter than the best M-EAX run and 8 of its 30 runs beat that run, but its standard deviation (32.6~km) is 2.1 times that of M-EAX, a run takes 66~s, and its median reaches its final 3003.2~km at about $3\times10^5$ evaluations, M-EAX at about $1.4\times10^5$.
\end{itemize}
The loop implementation averages 2991.2~km over 10 runs ($p=0.56$ against M-EAX; as it also replaces pair by pair, this does not prove equivalence) but needs 123.9~s per run, 5.3 times as long as M-EAX. Fig.~\ref{fig:conv}(a) shows that M-EAX leads the other algorithms after about $6\times10^4$ evaluations and essentially converges at around $1.5\times10^5$ evaluations. Thus HGS-R, tuned on separate seeds, matches M-EAX in mean quality on this instance, whereas M-EAX has the smaller sample standard deviation and its median reaches the final median of HGS-R with about half the evaluations. Fig.~\ref{fig:route} shows the best M-EAX plan: 2967.1~km with five reload detours, at Seoul (twice), Daegu, Changwon and Busan.

\subsection{Ablation}
\begin{table}[t]
\centering
\caption{Ablation of M-EAX (30 runs, km)}
\label{tab:ablation}
\setlength{\tabcolsep}{3pt}
\begin{tabular}{@{}>{\raggedright\arraybackslash}p{0.40\columnwidth}rrrc@{}}
\toprule
Variant & Mean & Std & Best & $p$-value \\
\midrule
Full M-EAX ($N=300$, entropy selection, mixed directions, final local search) & 2{,}995.3 & 15.4 & 2{,}967.1 & -- \\
Population $N=100$ & 3{,}036.6 & 36.7 & 2{,}992.7 & 9.1e-8 $+$ \\
Greedy selection (no edge entropy) & 3{,}013.1 & 20.5 & 2{,}985.7 & 1.6e-4 $+$ \\
Initial routes oriented to the better direction & 3{,}015.6 & 24.0 & 2{,}963.9 & 6.4e-5 $+$ \\
Without final local search & 2{,}997.1 & 14.3 & 2{,}971.2 & 0.469 $\approx$ \\
\bottomrule
\end{tabular}
\end{table}
Table~\ref{tab:ablation} reports the ablation of M-EAX; every variant is run 30 times.
\begin{itemize}
\item \textbf{Population size}: reducing $N$ from 300 to 100 worsens the mean by 41.4~km ($p=9.1\times10^{-8}$) and increases the standard deviation to 36.7~km. With $N=100$ the stagnation rule stops after 69{,}583--138{,}568 evaluations (at least 150{,}824 with $N=300$), so diversity and budget are confounded; the matrix implementation makes a large population affordable.
\item \textbf{Edge-entropy selection}: replacing it with greedy selection on the true cost worsens the mean by 17.8~km ($p=1.6\times10^{-4}$), consistent with the role of entropy selection in maintaining diversity in the original GA-EAX.
\item \textbf{Initial direction}: if every initial route is oriented to its cheaper decoded direction, the population tends to share one direction and the mean worsens by 20.3~km ($p=6.4\times10^{-5}$). This agrees with consequence~1 of Section~IV: directed EAX inherits the arcs of the parents, and arcs of a missing direction enter only through subtour merging.
\item \textbf{Final local search}: removing it changes the mean by only 1.9~km ($p=0.47$). The quality of M-EAX comes mainly from EAX itself rather than from local search, unlike MACO, for which \cite{anon2027} reports that the batch local search shortens the routes by 8.2\%--17.0\%.
\end{itemize}

\subsection{Speedup of Matrixization}
\begin{figure*}[t]
\centering
\figfile{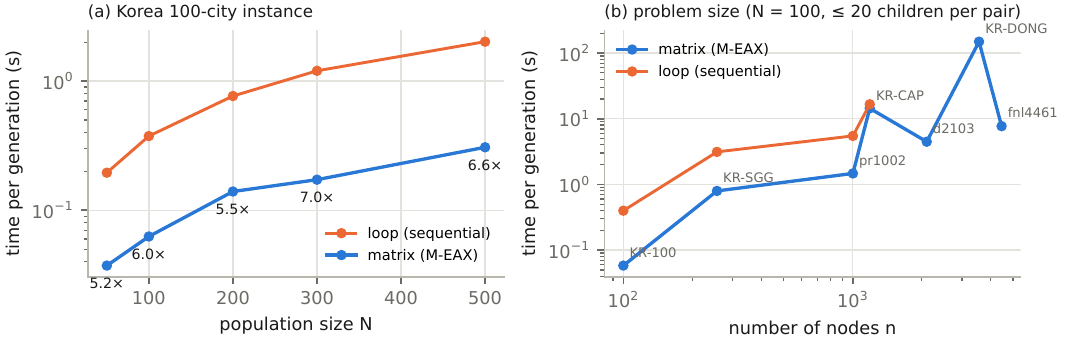}{width=0.80\textwidth}
\caption{Single-core time per generation of M-EAX versus (a) population size on the Korean 100-city instance (numbers: speedup of matrix over loop) and (b) problem size ($N=100$, at most 20 children per pair).}
\label{fig:speed}
\end{figure*}

Fig.~\ref{fig:speed} shows the time per generation of M-EAX (single core, median of three generations).

\textbf{Population size.} On the Korean 100-city instance, as $N$ grows from 50 to 500, the number of children per generation grows from 413 to 4072, and the matrix implementation is 5.2--7.0 times faster than the loop implementation (Fig.~\ref{fig:speed}(a)). On a single core both perform the same work; the speedup comes from replacing per-child scalar loops with vector operations on all children (Theorem~\ref{thm:cx}).

\textbf{Source of the speedup.} Batching exposes vector parallelism. Speedup depends on processor instructions and reload frequency (Supplementary Section~S2). Running times are therefore comparable only within one implementation, whereas the quality comparisons on the 100-city instance use the same evaluation budget; on the large instances all methods share time limits, so those comparisons also reflect implementation speed.

\textbf{Problem size.} With $N=100$ and at most 20 children per pair (about 2000 per generation), the time per generation grows roughly linearly with the number of nodes on the TSPLIB-derived instances, whose initial routes need only 2--4 detours (1.5, 4.5 and 7.7~s for 1002, 2103 and 4461 nodes; Fig.~\ref{fig:speed}(b)). Since each detour searches $O(n)$ reload points, it is much longer on KR-CAP (1187 nodes, 235 detours per route, 14.4~s) and KR-DONG (3557 nodes, 692 detours, 149~s). As children reload at different steps, few take part in each reload search, so the matrix speedup over the loop implementation falls from 3.7--6.9 times on pr1002, the 100-city instance and KR-SGG (4--68 detours per route) to 1.2 times on KR-CAP. Maintaining the nearest available reload point of every node for all children at once would probably be needed for national networks with tens of thousands of nodes on GPUs.

\subsection{Sensitivity to the Geometric Parameters}
\begin{figure*}[t]
\centering
\figfile{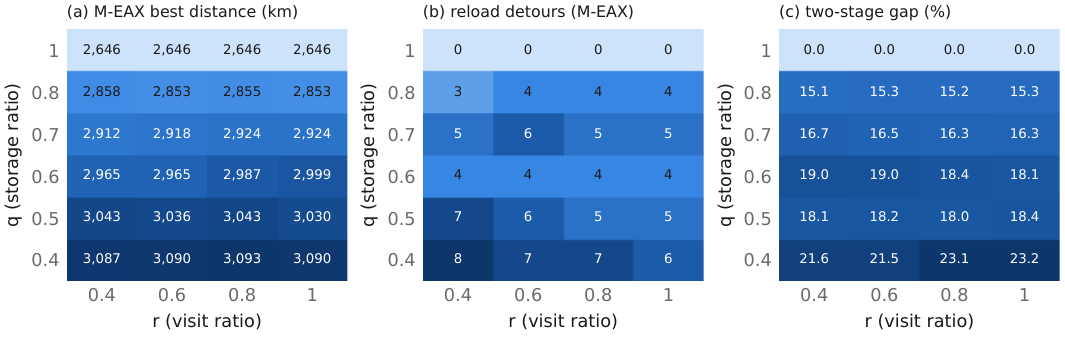}{width=0.80\textwidth}
\caption{Sensitivity to the geometric parameters: (a) best total distance of M-EAX; (b) its number of reload detours; (c) percentage by which M-EAX is shorter than the two-stage GA-EAX.}
\label{fig:sens}
\end{figure*}

Fig.~\ref{fig:sens} compares M-EAX (best of 5 runs per cell) with the two-stage GA-EAX on 24 combinations of $q\in\{0.4,0.5,0.6,0.7,0.8,1.0\}$ and $r\in\{0.4,0.6,0.8,1.0\}$.
\begin{itemize}
\item \textbf{The storage ratio $q$ sets the weight of replenishment.} The smaller $q$, the less storage small and medium cities have: the best total distance of M-EAX grows from 2853~km ($q=0.8$) to 3087--3093~km ($q=0.4$), and the number of detours from 3--4 to 6--8.
\item \textbf{The gap of the two-stage method widens as replenishment matters more.} M-EAX is 15.1\%--15.3\% shorter than the two-stage GA-EAX at $q=0.8$, 18\%--19\% at $q=0.5$--$0.6$, and 21.5\%--23.2\% at $q=0.4$.
\item \textbf{The degenerate case agrees with the TSP.} At $q=1$ the storage of every city other than the centre equals its demand, the vehicle never runs short, and the problem reduces to the TSP; both methods obtain the optimal pure-TSP length of 2646.0~km, showing that M-EAX behaves like EAX when no replenishment is needed.
\item \textbf{The visit ratio $r$ has little effect.} Differences within a row are mostly below 1\% and mainly due to random variation.
\end{itemize}
These results confirm the analysis of Section~IV from another angle: the larger the share of replenishment in the cost, the further the original GA-EAX, which optimizes only edge lengths, deviates.

\subsection{Multiple Vehicles and Multiple Depots}
\begin{figure*}[t]
\centering
\figfile{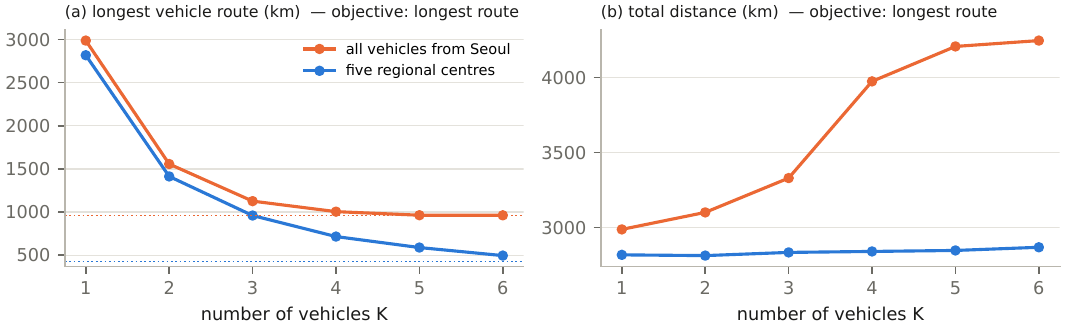}{width=0.80\textwidth}
\caption{Results versus the number of vehicles when the longest route is minimized ($K=1$: one vehicle): (a) longest route, dotted lines: theoretical lower bounds of the two modes; (b) total distance.}
\label{fig:multi}
\end{figure*}

\begin{figure*}[t]
\centering
\figfile{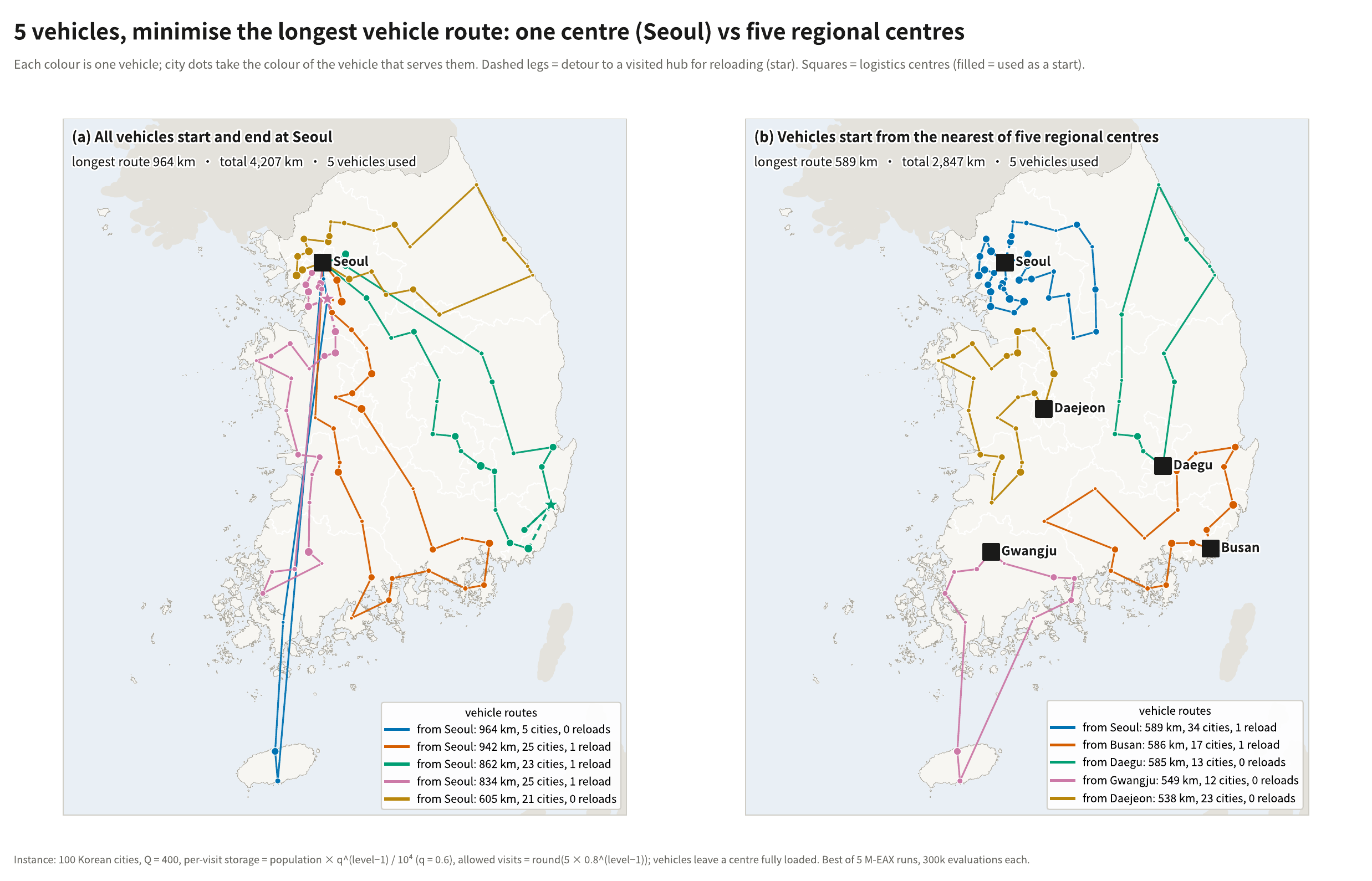}{width=0.80\textwidth}
\caption{Best five-vehicle plans minimizing the longest route. Vehicles start (a) from Seoul or (b) from the regional centre nearest to their first city. Each city has the color of its vehicle.}
\label{fig:multimap}
\end{figure*}

\begin{table}[t]
\centering
\caption{Multi-vehicle results: all vehicles from Seoul vs.\ from five regional centres (run with the best objective value among 5, km)}
\label{tab:multi}
\setlength{\tabcolsep}{3pt}
\begin{tabular}{@{}c rrr rrr@{}}
\toprule
 & \multicolumn{3}{c}{Single centre (Seoul)} & \multicolumn{3}{c}{Five regional centres} \\
\cmidrule(lr){2-4}\cmidrule(l){5-7}
$K$ & Longest & Total & Used & Longest & Total & Used \\
\midrule
\multicolumn{7}{@{}l}{\emph{Objective: minimize the longest vehicle route}} \\
2 & 1{,}556.7 & 3{,}100.3 & 2 & 1{,}413.1 & 2{,}812.3 & 2 \\
3 & 1{,}126.8 & 3{,}329.1 & 3 & 960.1 & 2{,}833.6 & 3 \\
4 & 1{,}005.2 & 3{,}973.8 & 4 & 716.2 & 2{,}840.1 & 4 \\
5 & 963.6 & 4{,}206.8 & 5 & 589.0 & 2{,}846.7 & 5 \\
6 & 962.5 & 4{,}245.7 & 6 & 495.7 & 2{,}867.7 & 6 \\
\midrule \multicolumn{7}{@{}l}{\emph{Objective: minimize the total distance}} \\
1 & 2{,}987.0 & 2{,}987.0 & 1 & 2{,}817.3 & 2{,}817.3 & 1 \\
2 & 2{,}865.2 & 2{,}959.1 & 2 & 2{,}731.5 & 2{,}731.5 & 1 \\
3 & 2{,}967.1 & 2{,}967.1 & 1 & 1{,}696.9 & 2{,}691.3 & 3 \\
4 & 2{,}213.5 & 2{,}950.7 & 3 & 1{,}696.9 & 2{,}670.5 & 3 \\
5 & 2{,}201.9 & 2{,}949.0 & 2 & 1{,}713.0 & 2{,}686.6 & 3 \\
6 & 2{,}793.9 & 2{,}963.6 & 2 & 1{,}696.9 & 2{,}670.5 & 3 \\
\bottomrule
\end{tabular}\\[2pt]
\footnotesize Note: vehicles used exclude local delivery by a centre to its own city (zero distance). The lower bound of the longest route is 962 km with the single centre (Seoul--Seogwipo round trip) and 427 km with five centres (Gwangju--Seogwipo round trip). Under the longest-route objective the objective value is the longest route $+10^{-3}\times$ total distance; both components of the reported run are shown. A vehicle reloads at a city served by another vehicle only after that service (Section~III-C).
\end{table}
Table~\ref{tab:multi} and Fig.~\ref{fig:multi} compare two ways of organizing delivery; each setting is run 5 times and the run with the best objective value is reported.
\begin{itemize}
\item \textbf{All vehicles from Seoul.} When the longest vehicle route is minimized, adding vehicles only trades total distance for time: with $K=5$ the longest route drops to 963.6~km while the total distance grows to 4206.8~km; with $K=6$ the longest route is 962.5~km, practically equal to the lower bound of 962~km (the Seoul--Seogwipo round trip), so more vehicles do not help. When the total distance is minimized, at most three vehicles are used and the total distance is 2949--2987~km.
\item \textbf{Vehicles from five regional centres.} Both measures improve. With $K=5$, the longest route is 589.0~km, 39\% shorter than with the single centre, and the total distance is 2846.7~km, 32\% shorter and even shorter than one vehicle covering everything from Seoul (2967.1~km). With $K=6$, the longest route is 495.7~km. When the total distance is minimized, three vehicles reduce it to 2670.5~km, 9.4\% shorter than the best single-centre result of 2949.0~km.
\end{itemize}
Multiple vehicles and centres require replacing only the decoder of M-EAX and the distance matrix used for subtour merging; all other steps are unchanged. Fig.~\ref{fig:multimap} shows the best plans of both modes with $K=5$: with a single centre, all vehicles make long radial round trips from Seoul, whereas with five centres each vehicle serves only its own region. Reloads at cities served by other vehicles are rare and respect the time rule of Section~III-C (Supplementary Section~S5).

\subsection{Large Instances}
\begin{table*}[t]
\centering
\caption{Results on large instances (mean $\pm$ standard deviation of 5 time-limited runs per method; the two-stage result is deterministic)}
\label{tab:large}
\resizebox{\textwidth}{!}{\begin{tabular}{@{}lrrrrrrrrcrr@{}}
\toprule
Instance & $n$ & Pure TSP (LKH) & Two-stage (detours) & HGS-R & HGS-R iters & M-EAX & M-EAX gens & Shorter than two-stage & $p$ (vs HGS-R) & M-EAX (LKH seed) & Limit / processes \\
\midrule
KR-SGG & 256 & 4{,}508.3 & 11{,}314.3 (78) & 5{,}117.9 $\pm$ 103.7 & 3714--13308 & 5{,}293.4 $\pm$ 58.4 & 1696--2009 & 53.2\% & 0.056 $\approx$ & 5{,}285.6 $\pm$ 32.3 & 600\,s / 10 \\
KR-CAP & 1187 & 2{,}793.5 & 3{,}687.9 (128) & 3{,}372.4 $\pm$ 24.4 & 0--7 & 3{,}379.7 $\pm$ 33.4 & 23--28 & 8.4\% & 0.841 $\approx$ & 3{,}285.2 $\pm$ 25.3 & 900\,s / 20 \\
KR-DONG & 3557 & 14{,}467.5 & 35{,}184.2 (550) & 17{,}261.8 $\pm$ 395.9 & 0 & 18{,}063.8 $\pm$ 515.1 & 9--11 & 48.7\% & 0.056 $\approx$ & 18{,}061.6 $\pm$ 535.5 & 1800\,s / 5 \\
pr1002 & 1002 & 259{,}066.7 & 273{,}964.3 (5) & 280{,}387.7 $\pm$ 1{,}758.0 & 0 & 262{,}468.7 $\pm$ 417.5 & 228--253 & 4.2\% & 0.008 $+$ & 261{,}196.3 $\pm$ 317.2 & 900\,s / 20 \\
fnl4461 & 4461 & 182{,}813.2 & 186{,}094.1 (1) & 196{,}122.8 $\pm$ 627.9 & 0 & 194{,}490.0 $\pm$ 282.5 & 209--243 & $-$4.5\% & 0.008 $+$ & 183{,}615.4 $\pm$ 319.2 & 1800\,s / 5 \\
\bottomrule
\end{tabular}}\\[2pt]
\footnotesize Note: KR-SGG: Korean si/gun/gu; KR-CAP: capital-area dongs; KR-DONG: dongs of the whole country; distances in km. pr1002 and fnl4461 use TSPLIB coordinate units, with populations synthesized by Zipf's law (exponent 1.12). M-EAX starts randomly; ``M-EAX (LKH seed)'', for reference only, adds the two-stage LKH tour and its reverse to the initial population. HGS-R has the same time limits as M-EAX and ran in the same batches (seeds 0--4). $p$: two-sided exact Wilcoxon rank-sum (Mann--Whitney) test of M-EAX against HGS-R, five runs each ($+$: M-EAX significantly better at the 0.05 level; $-$: significantly worse; $\approx$: no significant difference). The departure centre refills the vehicle at every pass ($s_0\ge Q$; Section~III-A). Shorter than two-stage is computed from the mean. Iters: children completed by HGS-R; 0 means that the education of the initial population was not finished within the limit. Processes: runs executed at the same time on one machine with 24 logical processors.
\end{table*}
Table~\ref{tab:large} gives the results on large instances. The Korean instances use the 2026 populations and boundaries of the administrative dongs \cite{mois2026,admdongkor}: KR-SGG has 256 si/gun/gu nodes, KR-CAP the 1187 dongs of the capital area and KR-DONG all 3557 dongs. TSPLIB \cite{reinelt1991} populations follow Zipf's law with the exponent 1.12 fitted to the 100 Korean cities (Supplementary Section~S7). Their departure centre refills the vehicle at every pass ($s_0\ge Q$; Section~III-A). The two-stage method computes the pure-TSP route with LKH instead of the first-stage EAX. M-EAX ($N=100$, $N_{\mathrm{ch}}=20$) stops only at a time limit of 600--1800~s, with no final local search; in ``M-EAX (LKH seed)'' the two-stage LKH route and its reverse replace 2 initial routes. Below, M-EAX means the randomly initialized version; LKH-seeded results are for reference only. Each method is run five times (seeds 0--4) on two identical Windows servers with 24 logical processors; HGS-R has the same time limits as M-EAX and generates its initial routes as M-EAX does. Each server ran 10 or 20 runs at once on KR-SGG, KR-CAP and pr1002, but only 5 on the largest, KR-DONG and fnl4461, to fit more generations (Supplementary Section~S4).

\textbf{Korean real data: many reload detours, severe failure of the two-stage method.}
\begin{itemize}
\item \emph{KR-SGG (256 nodes)}: once large cities such as Seoul and Busan are split into districts, no service node can fill a vehicle (only the departure centre can), so reloads are many and small: the two-stage method needs 78 reload detours and a total distance of 11314.3~km, 2.5 times the pure-TSP length; M-EAX reduces the total distance to 5293.4~km on average with about 12 detours, 53.2\% shorter.
\item \emph{KR-CAP (1187 dongs)}: M-EAX reduces 3687.9~km to 3379.7~km on average within 23--28 generations, 8.4\% shorter; with the LKH seed it reaches 3285.2~km, 10.9\% shorter.
\item \emph{KR-DONG (3557 dongs)}: the two-stage method needs 550 detours and a total distance of 35184.2~km, 2.4 times the pure-TSP length; within 1800~s M-EAX ran only 9--11 generations, yet reduced the total distance to 18063.8~km on average with about 141 detours, 48.7\% shorter.
\end{itemize}

\textbf{TSPLIB-derived instances: few reload detours, so the result depends mainly on the pure-TSP route.} With Zipf populations the top-ranked nodes have ample storage, and the two-stage routes need only 5 (pr1002) and 1 (fnl4461) reload detours, 5.8\% and 1.8\% longer than the pure-TSP routes. On pr1002, M-EAX shortens the two-stage result by 4.2\% on average, ending 1.3\% above the pure-TSP route. On fnl4461, M-EAX ends 4.5\% longer than the two-stage method (an unfavourable result): the two-stage route comes from LKH, whereas M-EAX starts from ``randomized nearest neighbor plus 2-opt'' routes and ran only 209--243 generations within 1800~s; with the LKH seed it shortens the two-stage result by 1.3\%.

\textbf{HGS-R.} HGS-R educates each child until no further improvement. It completed 3714--13308 iterations on KR-SGG and at most seven on KR-CAP. On the other three instances, initialization used the entire budget, so results reflect local search on initial routes. Because this local search evaluates moves by the decoded cost, HGS-R has lower means than M-EAX on KR-SGG (M-EAX 3.4\% longer on average) and KR-DONG (4.6\% longer), although with five runs each the exact test gives only $p=0.056$; on KR-CAP the two do not differ ($p=0.841$), and on pr1002 and fnl4461 M-EAX is 6.4\% and 0.8\% shorter ($p=0.008$). These results suggest that M-EAX would profit from local search on the decoded cost when, as on KR-DONG, few generations fit into the time limit.

\textbf{Dependence on the hub.} If later passes through the departure centre could load at most $p_0/u$, the fixed M-EAX routes would be 3.1\% shorter, 2.1\% longer and 6.8\% shorter than the two-stage routes on the three Korean instances (Supplementary Section~S7); the large advantages rest on a refilling hub.

With a refilling hub, the advantage of M-EAX grows with the reload detours of the two-stage solutions (under 1 per 100 nodes on the TSPLIB-derived instances, 11--30 on the Korean ones). With few detours, the pure-TSP route dominates and the LKH-based two-stage method is highly competitive: on fnl4461, the largest such instance, M-EAX needs the LKH seed to improve on it within the time limit.

\section{Discussion}
\textbf{Approximation by the decoder.} Even Theorem~\ref{thm:conv}(iii) guarantees optimality only over service orders evaluated by the greedy decoder. On the example of Section~IV, the greedy plan of the order $(1,2,3,4)$ (length 20) is 25\% longer than the optimal walk $0\to1\to0\to2\to3\to0\to4\to0$ (16), which reloads before running short. A later version of \cite{anon2027} replaces the greedy decoder by an exact reload decoder with a label budget, shortening the mean ant-colony route on the 100-city instance from 3081.7 to 2869.9~km \cite{anon2026erd}. The comparisons of Section~VI hold for the greedy decoder used by all methods. Our next steps are to use the exact decoder in M-EAX, which changes only the decoder, and to let the crossover act directly on reload decisions.

\textbf{Choice of competitors.} Vehicle-routing testing guidelines for learning-based methods recommend the best problem-specific baselines, such as HGS-CVRP, FILO, LKH-3 and SISR for the CVRP \cite{accorsi2022guidelines}. To our knowledge, none supports limited revisits to served cities for reloading. To isolate the search strategy, HGS-R keeps the population management, crossover and education of the state-of-the-art HGS and evaluates every solution with our decoder. The two-stage baseline optimizes distance first with EAX on 100 cities and LKH on larger instances. All competitors share the decoder, and the evaluation limit on the 100-city instance; on large instances all methods share the time limits of M-EAX.

\textbf{Distances and time.} We used great-circle distances; a road--ferry distance matrix for 85 Korean cities has recently been built \cite{yong2026korea}. Road distances, travel times and time windows enter only the decoder, since the rest of M-EAX needs only a distance matrix and a batch decoder.

\textbf{Parallel hardware and larger scales.} By Theorem~\ref{thm:cx}, the parallel depth of a generation does not depend on the population or the number of children; on GPUs, which we have not tested, all children could be decoded at once in a tensorized framework such as EvoX \cite{huang2025evox}. Our largest instance (4461 nodes) remains far smaller than the million-customer CVRP instances solved by FILO2 \cite{accorsi2024million}.

\textbf{Centres in the crossover.} The M-EAX decoder assigns each vehicle the centre nearest to its first city, whereas multi-depot EAX variants handle depots in the crossover \cite{zou2025tiea,zou2024llrp,he2023minmax,he2026clrp}; letting the crossover choose centres is future work.

\section{Conclusion}
This paper studied hierarchical multi-visit replenishment routing in national logistics, where storage and allowed visits decrease geometrically with the population level and vehicles return to served cities to reload. We proved that the replenishment cost depends on the travel direction and cannot be decomposed into any arc costs, so the undirected representation and edge-length evaluation of the original GA-EAX both fail; experiments show that the original evaluation almost always misjudges in late generations, and that the two-stage approach is 21.6\% longer than direct optimization, with the gap growing as replenishment matters more. We proposed the matrix-based GA-EAX: directed AB-cycles are characterized as the cycles of the permutation $\sigma_B^{-1}\circ\sigma_A$ and found by pointer doubling in $O(\log n)$ matrix steps, and subtour merging, replenishment decoding and entropy selection are performed in batches over all children; we gave the per-generation complexity (with parallel depth independent of the population size) and convergence results. On the Korean 100-city instance, under the same greedy decoder, M-EAX and HGS-R, a hybrid genetic search adapted to our decoder, have the lowest means and are tied (0.1\% apart, not significant); the sample standard deviation of M-EAX is about half that of HGS-R, and its median reaches the final median of HGS-R with about half the evaluations. The matrix implementation is 5.3 times faster per run than the loop implementation, and an independent reimplementation reproduces all 100-city results bit for bit; experiments with multiple vehicles, multiple centres and large instances further show that the framework adapts to different logistics scenarios by replacing only the decoder, and that, with a departure centre that refills the vehicle, its advantage over the two-stage approach grows with the number of reload detours a route needs; on a synthetic 4461-node instance with almost no reloading, the time-limited M-EAX beats the LKH-based two-stage method only when seeded with the LKH route, and on two of the three Korean large instances (tied on KR-CAP) HGS-R, whose local search acts on the decoded cost, has lower means within the time limits (M-EAX 3.4\% and 4.6\% longer on average over five runs; exact $p=0.056$). Future work includes the exact reload decoder of \cite{anon2026erd} and local search on the decoded cost inside M-EAX, road distances, travel times, time windows, and a GPU implementation for networks with tens of thousands of nodes.

\section*{Acknowledgment}
The original idea of this work was proposed by Professor ZHANG Jun. Under Professor Zhang's direction, an AI system was used to implement the algorithm code and help prepare the manuscript. The other authors ran the experiments and checked the code, the results and the text. The authors take full responsibility for the content.

\balance


\begin{thebibliography}{99}
\bibitem{laporte1992} G. Laporte, ``The traveling salesman problem: An overview of exact and approximate algorithms,'' \emph{Eur. J. Oper. Res.}, vol. 59, no. 2, pp. 231--247, 1992.
\bibitem{vidal2013} T. Vidal, T. G. Crainic, M. Gendreau, and C. Prins, ``Heuristics for multi-attribute vehicle routing problems: A survey and synthesis,'' \emph{Eur. J. Oper. Res.}, vol. 231, no. 1, pp. 1--21, 2013.
\bibitem{coelho2014} L. C. Coelho, J.-F. Cordeau, and G. Laporte, ``Thirty years of inventory routing,'' \emph{Transp. Sci.}, vol. 48, no. 1, pp. 1--19, 2014.
\bibitem{zhao2026irp} J. Zhao, C. Archetti, T. A. Pham, and T. Vidal, ``Large neighborhood and hybrid genetic search for inventory routing problems,'' \emph{Eur. J. Oper. Res.}, vol. 332, no. 3, pp. 808--821, 2026.
\bibitem{angelelli2002} E. Angelelli and M. G. Speranza, ``The periodic vehicle routing problem with intermediate facilities,'' \emph{Eur. J. Oper. Res.}, vol. 137, no. 2, pp. 233--247, 2002.
\bibitem{avolio2025mdvrpitw} M. Avolio, M. Di Francesco, A. Fuduli, E. Gorgone, and R. Wolfler Calvo, ``Multi-day routes in a multi-depot vehicle routing problem with intermediate replenishment facilities and time windows,'' \emph{Comput. Oper. Res.}, vol. 182, Art. no. 107084, 2025.
\bibitem{erdogan2012} S. Erdo\u{g}an and E. Miller-Hooks, ``A green vehicle routing problem,'' \emph{Transp. Res. Part E}, vol. 48, no. 1, pp. 100--114, 2012.
\bibitem{kucukoglu2021evrp} I. Kucukoglu, R. Dewil, and D. Cattrysse, ``The electric vehicle routing problem and its variations: A literature review,'' \emph{Comput. Ind. Eng.}, vol. 161, Art. no. 107650, 2021.
\bibitem{cattaruzza2016} D. Cattaruzza, N. Absi, and D. Feillet, ``Vehicle routing problems with multiple trips,'' \emph{4OR}, vol. 14, no. 3, pp. 223--259, 2016.
\bibitem{crevier2007} B. Crevier, J.-F. Cordeau, and G. Laporte, ``The multi-depot vehicle routing problem with inter-depot routes,'' \emph{Eur. J. Oper. Res.}, vol. 176, no. 2, pp. 756--773, 2007.
\bibitem{sluijk2023review} N. Sluijk, A. M. Florio, J. Kinable, N. Dellaert, and T. Van Woensel, ``Two-echelon vehicle routing problems: A literature review,'' \emph{Eur. J. Oper. Res.}, vol. 304, no. 3, pp. 865--886, 2023.
\bibitem{hernandez2022sd1pdtsp} H. Hern\'{a}ndez-P\'{e}rez and J.-J. Salazar-Gonz\'{a}lez, ``A branch-and-cut algorithm for the split-demand one-commodity pickup-and-delivery travelling salesman problem,'' \emph{Eur. J. Oper. Res.}, vol. 297, no. 2, pp. 467--483, 2022.
\bibitem{nagata1997} Y. Nagata and S. Kobayashi, ``Edge assembly crossover: A high-power genetic algorithm for the traveling salesman problem,'' in \emph{Proc. 7th Int. Conf. Genetic Algorithms}, 1997, pp. 450--457.
\bibitem{nagata2013} Y. Nagata and S. Kobayashi, ``A powerful genetic algorithm using edge assembly crossover for the traveling salesman problem,'' \emph{INFORMS J. Comput.}, vol. 25, no. 2, pp. 346--363, 2013.
\bibitem{heins2024lkh} J. Heins, L. Sch\"{a}permeier, P. Kerschke, and D. Whitley, ``Dancing to the state of the art? How candidate lists influence LKH for solving the traveling salesperson problem,'' in \emph{Parallel Problem Solving from Nature -- PPSN XVIII} (Lecture Notes in Computer Science, vol. 15148). Cham, Switzerland: Springer, 2024, pp. 100--115.
\bibitem{nagata2012atsp} Y. Nagata and D. Soler, ``A new genetic algorithm for the asymmetric traveling salesman problem,'' \emph{Expert Syst. Appl.}, vol. 39, no. 10, pp. 8947--8953, 2012.
\bibitem{nagata2009cvrp} Y. Nagata and O. Br\"{a}ysy, ``Edge assembly-based memetic algorithm for the capacitated vehicle routing problem,'' \emph{Networks}, vol. 54, no. 4, pp. 205--215, 2009.
\bibitem{nagata2010vrptw} Y. Nagata, O. Br\"{a}ysy, and W. Dullaert, ``A penalty-based edge assembly memetic algorithm for the vehicle routing problem with time windows,'' \emph{Comput. Oper. Res.}, vol. 37, no. 4, pp. 724--737, 2010.
\bibitem{he2023gEAX} P. He and J.-K. Hao, ``General edge assembly crossover-driven memetic search for split delivery vehicle routing,'' \emph{Transp. Sci.}, vol. 57, no. 2, pp. 482--511, 2023.
\bibitem{he2023minmax} P. He and J.-K. Hao, ``Memetic search for the minmax multiple traveling salesman problem with single and multiple depots,'' \emph{Eur. J. Oper. Res.}, vol. 307, no. 3, pp. 1055--1070, 2023.
\bibitem{he2026clrp} P. He, J.-K. Hao, and Q. Wu, ``A hybrid genetic algorithm with multi-population for capacitated location routing,'' \emph{INFORMS J. Comput.}, vol. 38, no. 3, pp. 829--843, 2026.
\bibitem{zou2025tiea} Y. Zou, J.-K. Hao, and Q. Wu, ``A two-individual evolutionary algorithm for cumulative capacitated vehicle routing with single and multiple depots,'' \emph{IEEE Trans. Evol. Comput.}, vol. 29, no. 2, pp. 505--518, 2025.
\bibitem{zou2024llrp} Y. Zou, J.-K. Hao, and Q. Wu, ``A reinforcement learning guided hybrid evolutionary algorithm for the latency location routing problem,'' \emph{Comput. Oper. Res.}, vol. 170, Art. no. 106758, 2024.
\bibitem{zhang2006pec} J. Zhang, H. S.-H. Chung, and W.-L. Lo, ``Pseudocoevolutionary genetic algorithms for power electronic circuits optimization,'' \emph{IEEE Trans. Syst., Man, Cybern. C}, vol. 36, no. 4, pp. 590--598, 2006.
\bibitem{anon2027} J. Zhang, W.-J. Yu, T. Qian, E. J. Kwak, S.-W. Jeon, H. Ding, Q. Jiang, H. Jin, H. Nam, and C. Zhou, ``Matrix-based ant colony search with batched decoding for hierarchical replenishment routing: A stylized case study based on Korean city data,'' arXiv:2611.15338v1, Nov. 2026.
\bibitem{sun2023maco} B. Sun, C. Wang, Z.-L. Zheng, Y. Lin, W.-J. Yu, and M.-X. Li, ``Matrix-based ant colony optimization for large-scale balanced multiple traveling salesmen problem,'' in \emph{Proc. 15th Int. Conf. Adv. Comput. Intell. (ICACI)}, 2023, pp. 1--6.
\bibitem{ropke2006} S. Ropke and D. Pisinger, ``An adaptive large neighborhood search heuristic for the pickup and delivery problem with time windows,'' \emph{Transp. Sci.}, vol. 40, no. 4, pp. 455--472, 2006.
\bibitem{vidal2022} T. Vidal, ``Hybrid genetic search for the CVRP: Open-source implementation and SWAP* neighborhood,'' \emph{Comput. Oper. Res.}, vol. 140, Art. no. 105643, 2022.
\bibitem{zheng2023rhga} J. Zheng, J. Zhong, M. Chen, and K. He, ``A reinforced hybrid genetic algorithm for the traveling salesman problem,'' \emph{Comput. Oper. Res.}, vol. 157, Art. no. 106249, 2023.
\bibitem{heins2025repair} J. Heins, D. Whitley, and P. Kerschke, ``To repair or not to repair? Investigating the importance of AB-cycles for the state-of-the-art TSP heuristic EAX,'' in \emph{Proc. Genet. Evol. Comput. Conf. (GECCO)}, 2025, pp. 231--239.
\bibitem{carvalho2025gpx3} O. Quevedo de Carvalho and D. Whitley, ``Dramatically faster partition crossover for the traveling salesman problem,'' in \emph{Proc. Genet. Evol. Comput. Conf. (GECCO)}, 2025, pp. 818--826.
\bibitem{he2023profits} P. He, J.-K. Hao, and Q. Wu, ``Hybrid genetic algorithm for undirected traveling salesman problems with profits,'' \emph{Networks}, vol. 82, no. 3, pp. 189--221, 2023.
\bibitem{he2024hpmp} P. He, J.-K. Hao, and Q. Wu, ``A hybrid genetic algorithm for the Hamiltonian $p$-median problem,'' \emph{Networks}, vol. 83, no. 2, pp. 348--367, 2024.
\bibitem{zhou2025cluvrp} Y. Zhou, L. Liu, U. Benlic, Z.-C. Li, and Q. Wu, ``Solving soft and hard-clustered vehicle routing problems: A bi-population collaborative memetic search approach,'' \emph{Eur. J. Oper. Res.}, vol. 324, no. 3, pp. 825--838, 2025.
\bibitem{he2022mtsp} P. He and J.-K. Hao, ``Hybrid search with neighborhood reduction for the multiple traveling salesman problem,'' \emph{Comput. Oper. Res.}, vol. 142, Art. no. 105726, 2022.
\bibitem{lu2022ctsp} Y. Lu, J.-K. Hao, and Q. Wu, ``Solving the clustered traveling salesman problem via traveling salesman problem methods,'' \emph{PeerJ Comput. Sci.}, vol. 8, Art. no. e972, 2022.
\bibitem{wei2024mlcarpif} C. Wei, S. W{\o}hlk, and A. Che, ``A multi-level capacitated arc routing problem with intermediate facilities in waste collection,'' \emph{Comput. Oper. Res.}, vol. 167, Art. no. 106671, 2024.
\bibitem{marques2022twoechelon} G. Marques, R. Sadykov, R. Dupas, and J.-C. Deschamps, ``A branch-cut-and-price approach for the single-trip and multi-trip two-echelon vehicle routing problem with time windows,'' \emph{Transp. Sci.}, vol. 56, no. 6, pp. 1598--1617, 2022.
\bibitem{zhou2024twoechelon} G. Zhou, D. Li, J. Bian, and Y. Zhang, ``Two-echelon time-dependent vehicle routing problem with simultaneous pickup and delivery and satellite synchronization,'' \emph{Comput. Oper. Res.}, vol. 167, Art. no. 106600, 2024.
\bibitem{jia2022cbaco} Y.-H. Jia, Y. Mei, and M. Zhang, ``Confidence-based ant colony optimization for capacitated electric vehicle routing problem with comparison of different encoding schemes,'' \emph{IEEE Trans. Evol. Comput.}, vol. 26, no. 6, pp. 1394--1408, 2022.
\bibitem{jia2022baco} Y.-H. Jia, Y. Mei, and M. Zhang, ``A bilevel ant colony optimization algorithm for capacitated electric vehicle routing problem,'' \emph{IEEE Trans. Cybern.}, vol. 52, no. 10, pp. 10855--10868, 2022.
\bibitem{sahin2022mdmt} M. K. \c{S}ahin and H. Yaman, ``A branch and price algorithm for the heterogeneous fleet multi-depot multi-trip vehicle routing problem with time windows,'' \emph{Transp. Sci.}, vol. 56, no. 6, pp. 1636--1657, 2022.
\bibitem{vidal2012} T. Vidal, T. G. Crainic, M. Gendreau, N. Lahrichi, and W. Rei, ``A hybrid genetic algorithm for multidepot and periodic vehicle routing problems,'' \emph{Oper. Res.}, vol. 60, no. 3, pp. 611--624, 2012.
\bibitem{wouda2024pyvrp} N. A. Wouda, L. Lan, and W. Kool, ``PyVRP: A high-performance VRP solver package,'' \emph{INFORMS J. Comput.}, vol. 36, no. 4, pp. 943--955, 2024.
\bibitem{accorsi2021filo} L. Accorsi and D. Vigo, ``A fast and scalable heuristic for the solution of large-scale capacitated vehicle routing problems,'' \emph{Transp. Sci.}, vol. 55, no. 4, pp. 832--856, 2021.
\bibitem{accorsi2024million} L. Accorsi and D. Vigo, ``Routing one million customers in a handful of minutes,'' \emph{Comput. Oper. Res.}, vol. 164, Art. no. 106562, 2024.
\bibitem{cavaliere2024spd} F. Cavaliere, L. Accorsi, D. Lagan\`{a}, R. Musmanno, and D. Vigo, ``An efficient heuristic for very large-scale vehicle routing problems with simultaneous pickup and delivery,'' \emph{Transp. Res. E, Logist. Transp. Rev.}, vol. 186, Art. no. 103550, 2024.
\bibitem{zhou2025learning} F. Zhou, A. Lischka, B. Kulcs\'{a}r, J. Wu, M. Haghir Chehreghani, and G. Laporte, ``Learning for routing: A guided review of recent developments and future directions,'' \emph{Transp. Res. E, Logist. Transp. Rev.}, vol. 202, Art. no. 104278, 2025.
\bibitem{wu2022bacs} L.-J. Wu, L. Shi, Z.-H. Zhan, K.-K. Lai, and J. Zhang, ``A buffer-based ant colony system approach for dynamic cold chain logistics scheduling,'' \emph{IEEE Trans. Emerg. Topics Comput. Intell.}, vol. 6, no. 6, pp. 1438--1452, 2022.
\bibitem{zhan2022} Z.-H. Zhan, J. Zhang, Y. Lin, J.-Y. Li, T. Huang, X.-Q. Guo, F.-F. Wei, S. Kwong, X.-Y. Zhang, and R. You, ``Matrix-based evolutionary computation,'' \emph{IEEE Trans. Emerg. Topics Comput. Intell.}, vol. 6, no. 2, pp. 315--328, 2022.
\bibitem{li2024maco} X. Li, M. Cao, J.-Y. Li, J. Xu, J. Zhang, and Z.-H. Zhan, ``Matrix-based ant colony optimization,'' in \emph{Proc. Genet. Evol. Comput. Conf. Companion (GECCO)}, 2024, pp. 747--750.
\bibitem{li2024macs} X. Li, J.-Y. Li, C.-H. Chen, Z.-H. Zhan, S. Kwong, and J. Zhang, ``Matrix-based ant colony system for traveling salesman problem,'' in \emph{Proc. IEEE Int. Conf. Syst., Man, Cybern. (SMC)}, 2024, pp. 1358--1363.
\bibitem{qiu2027m2opt} C.-K. Qiu, G.-W. Song, Q. Yang, D.-T. Duan, P.-L. Xu, X.-D. Gao, Z.-Y. Lu, and J. Zhang, ``Matrix-based ant colony optimization with matrix-based 2-opt for traveling salesman problem,'' in \emph{Parallel Problem Solving from Nature -- PPSN XIX} (Lecture Notes in Computer Science, vol. 16986). Cham, Switzerland: Springer, 2027, pp. 469--484, doi: 10.1007/978-3-032-36223-0\_29.
\bibitem{sun2026taco} B. Sun, W.-J. Yu, X.-F. Liu, J. Zhong, J.-Y. Li, Z.-H. Zhan, S. Kwong, and J. Zhang, ``Tensor-based ant colony optimization for set meal design in online-to-offline restaurants,'' \emph{IEEE Trans. Cybern.}, vol. 56, no. 5, pp. 2888--2901, 2026.
\bibitem{sun2024mde} P.-F. Sun, J.-Y. Li, M.-Y. Li, Z.-Y. Gao, H. Jin, S.-W. Jeon, and J. Zhang, ``Tour multi-route planning with matrix-based differential evolution,'' \emph{IEEE Trans. Intell. Transp. Syst.}, vol. 25, no. 9, pp. 11753--11767, 2024.
\bibitem{duan2025heliostat} D.-T. Duan, J.-Y. Li, B. Sun, X.-F. Liu, Q. Yang, Q.-J. Jiang, Z.-H. Zhan, S. Kwong, and J. Zhang, ``Large-scale heliostat field optimization for solar power tower system using matrix-based differential evolution,'' \emph{IEEE Trans. Artif. Intell.}, vol. 6, no. 9, pp. 2422--2436, 2025.
\bibitem{bai2025uav} Y. Bai, P.-F. Sun, T.-H. Wang, B. Sun, W.-J. Yu, J.-H. Zhong, G.-H. Song, S.-W. Jeon, S. T. W. Kwong, and J. Zhang, ``UAV path planning for data collection from wireless sensor network with matrix-based evolutionary computation,'' \emph{IEEE Trans. Intell. Transp. Syst.}, vol. 26, no. 9, pp. 13672--13687, 2025.
\bibitem{huang2025evox} B. Huang, R. Cheng, Z. Li, Y. Jin, and K. C. Tan, ``EvoX: A distributed GPU-accelerated framework for scalable evolutionary computation,'' \emph{IEEE Trans. Evol. Comput.}, vol. 29, no. 5, pp. 1649--1662, 2025.
\bibitem{liang2026tensor} Z. Liang, H. Li, N. Yu, K. Sun, and R. Cheng, ``Bridging evolutionary multiobjective optimization and GPU acceleration via tensorization,'' \emph{IEEE Trans. Evol. Comput.}, vol. 30, no. 1, pp. 420--434, 2026.
\bibitem{liang2024rvea} Z. Liang, T. Jiang, K. Sun, and R. Cheng, ``GPU-accelerated evolutionary multiobjective optimization using tensorized RVEA,'' in \emph{Proc. Genet. Evol. Comput. Conf. (GECCO)}, 2024, pp. 566--575.
\bibitem{yang2024tensoraco} L. Yang, T. Jiang, and R. Cheng, ``Tensorized ant colony optimization for GPU acceleration,'' in \emph{Proc. Genet. Evol. Comput. Conf. Companion (GECCO)}, 2024, pp. 755--758.
\bibitem{wu2026evogp} Z. Wu, L. Wang, K. Sun, Z. Li, and R. Cheng, ``Enabling population-level parallelism in tree-based genetic programming for GPU acceleration,'' \emph{IEEE Trans. Evol. Comput.}, early access, 2026, doi: 10.1109/TEVC.2026.3663396.
\bibitem{jaja1992} J. J\'{a}J\'{a}, \emph{An Introduction to Parallel Algorithms}. Reading, MA, USA: Addison-Wesley, 1992.
\bibitem{rudolph1994} G. Rudolph, ``Convergence analysis of canonical genetic algorithms,'' \emph{IEEE Trans. Neural Netw.}, vol. 5, no. 1, pp. 96--101, 1994.
\bibitem{mois2026} Ministry of the Interior and Safety, Republic of Korea, ``Resident registration population statistics (by administrative dong and age),'' Aug.--Sep. 2026. [Online]. Available: \url{https://jumin.mois.go.kr}
\bibitem{admdongkor} vuski, ``admdongkor: Administrative boundaries of South Korea (SGIS, 2026-07-01 version),'' GitHub repository, CC BY 4.0. [Online]. Available: \url{https://github.com/vuski/admdongkor}
\bibitem{helsgaun2000} K. Helsgaun, ``An effective implementation of the Lin--Kernighan traveling salesman heuristic,'' \emph{Eur. J. Oper. Res.}, vol. 126, no. 1, pp. 106--130, 2000.
\bibitem{helsgaun2017} K. Helsgaun, ``An extension of the Lin--Kernighan--Helsgaun TSP solver for constrained traveling salesman and vehicle routing problems,'' Roskilde Univ., Roskilde, Denmark, Tech. Rep., 2017.
\bibitem{voigt2025alns} S. Voigt, ``A review and ranking of operators in adaptive large neighborhood search for vehicle routing problems,'' \emph{Eur. J. Oper. Res.}, vol. 322, no. 2, pp. 357--375, 2025.
\bibitem{dorigo1997} M. Dorigo and L. M. Gambardella, ``Ant colony system: A cooperative learning approach to the traveling salesman problem,'' \emph{IEEE Trans. Evol. Comput.}, vol. 1, no. 1, pp. 53--66, 1997.
\bibitem{moscato2003} P. Moscato and C. Cotta, ``A gentle introduction to memetic algorithms,'' in \emph{Handbook of Metaheuristics}, F. Glover and G. A. Kochenberger, Eds. Boston, MA, USA: Springer, 2003, pp. 105--144.
\bibitem{derrac2011} J. Derrac, S. Garc\'{i}a, D. Molina, and F. Herrera, ``A practical tutorial on the use of nonparametric statistical tests as a methodology for comparing evolutionary and swarm intelligence algorithms,'' \emph{Swarm Evol. Comput.}, vol. 1, no. 1, pp. 3--18, 2011.
\bibitem{reinelt1991} G. Reinelt, ``TSPLIB---A traveling salesman problem library,'' \emph{ORSA J. Comput.}, vol. 3, no. 4, pp. 376--384, 1991.
\bibitem{anon2026erd} J. Zhang, W.-J. Yu, T. Qian, E. J. Kwak, S.-W. Jeon, H. Ding, Q. Jiang, H. Jin, H. Nam, and C. Zhou, ``ERD-MACO: Exact reload decoding in matrix-based ant colony optimization for hierarchical replenishment routing,'' arXiv:2611.15338v2, Nov. 2026.
\bibitem{accorsi2022guidelines} L. Accorsi, A. Lodi, and D. Vigo, ``Guidelines for the computational testing of machine learning approaches to vehicle routing problems,'' \emph{Oper. Res. Lett.}, vol. 50, no. 2, pp. 229--234, 2022.
\bibitem{yong2026korea} S. Y. Yong and M. A. I. bin Haji Md Safriudin, ``A reproducible data-driven framework for national-scale road-ferry accessibility in South Korea,'' \emph{Transp. Res. Interdiscip. Perspect.}, vol. 39, Art. no. 102146, 2026.
\end{thebibliography}
\end{document}